\documentclass[11pt]{article}
\ifdefined\pdfminorversion\pdfminorversion=7\relax\fi
\PassOptionsToPackage{hyperfootnotes=false}{hyperref}
\usepackage[preprint]{acl}

\usepackage{times}
\usepackage{latexsym}
\usepackage[T1]{fontenc}
\usepackage[utf8]{inputenc}
\usepackage{microtype}
\usepackage{graphicx}
\usepackage{booktabs}

\hypersetup{
    pdftitle={Benchmarking and Improving GraphRAG Methods Under Polysemous Scenarios},
    pdfauthor={Chenfeng Xu, Tao Gong, Qi Chu, Nenghai Yu}
}

\title{Benchmarking and Improving GraphRAG\\
Methods Under Polysemous Scenarios}
\author{
    Chenfeng Xu\textsuperscript{1,2}\quad
    Tao Gong\textsuperscript{1,2}\thanks{Corresponding author.\qquad\textit{Preprint.}}\quad
    Qi Chu\textsuperscript{1,2}\quad
    Nenghai Yu\textsuperscript{1,2}\\[4pt]
    \normalsize\textsuperscript{1}School of Cyber Science and Technology, University of Science and Technology of China\\
    \normalsize\textsuperscript{2}Anhui Province Key Laboratory of Digital Security
}

\begin{document}
\setcounter{footnote}{1}
\maketitle
\begin{abstract}
Graph Retrieval-Augmented Generation (GraphRAG) has shown advantages in complex question answering tasks such as multihop reasoning, since it can organize external knowledge into knowledge graphs constructed by large language models. However, to preserve graph connectivity, existing GraphRAG methods often merge entity nodes with the same or similar surface names, potentially mixing knowledge about distinct concepts within a single node and introducing irrelevant information. To study this underexplored problem, we construct PolysemyQA, a question answering benchmark designed for polysemous scenarios, and evaluate multiple existing GraphRAG methods on it. Our findings reveal that polysemy leads to a clear drop in the answer accuracy of existing GraphRAG methods.
We propose DeNoM, a plug-in method for reducing same-name entity noise. DeNoM decouples mixed entity knowledge into independently selectable nodes and filters irrelevant knowledge based on context, achieving finer-grained noise filtering. Experimental results show that DeNoM consistently improves the performance of multiple existing GraphRAG methods in polysemous scenarios while also boosting their performance on general question answering benchmarks such as HotpotQA, 2WikiMultihopQA, and MuSiQue.
\end{abstract}

\section{Introduction}

\begin{figure}[t]
    \centering
    \includegraphics[width=\columnwidth]{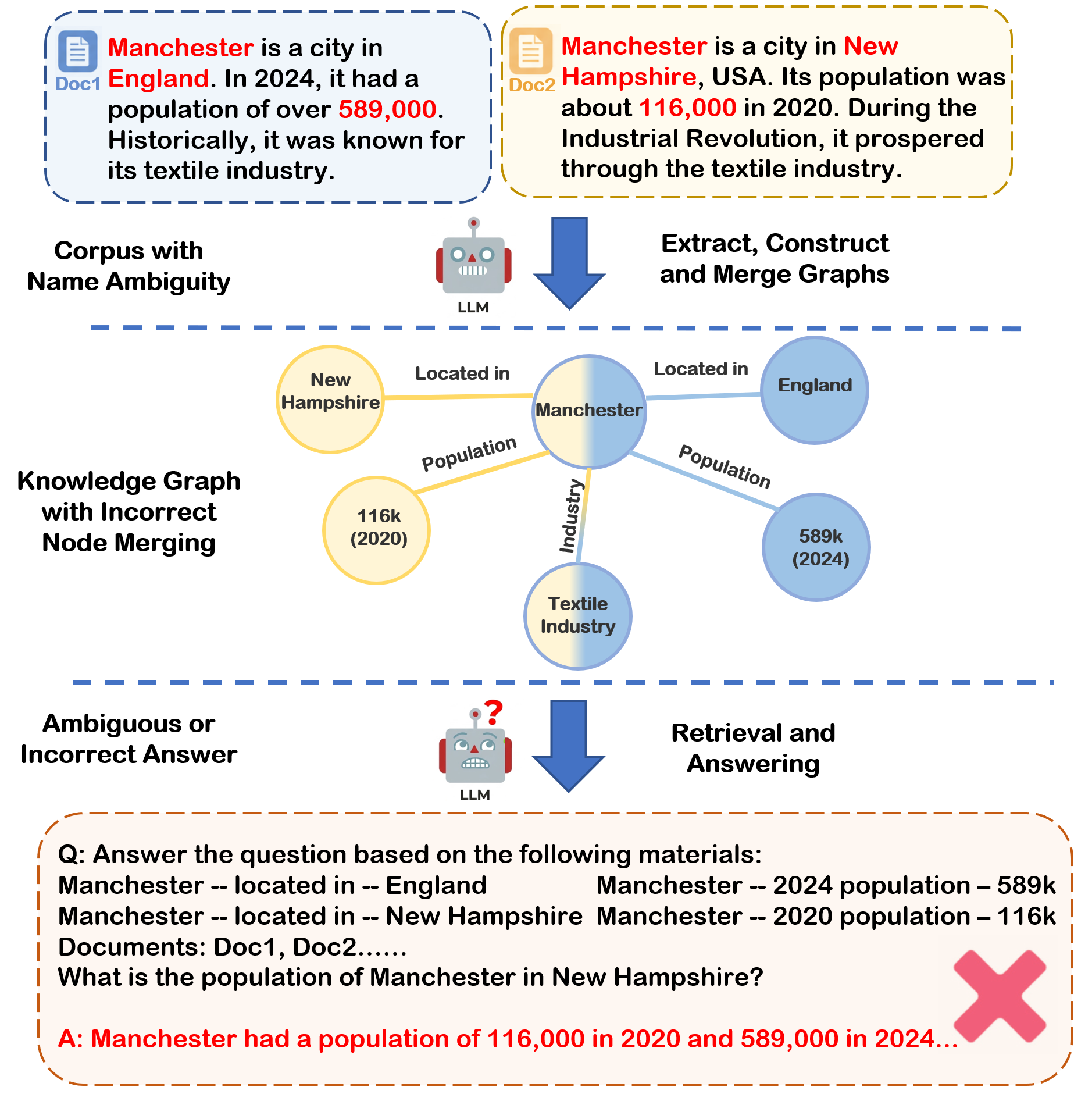}
    \caption{Illustration of the polysemy challenge in GraphRAG. Different
    mentions of ``Manchester'' are incorrectly merged, leading to an inaccurate
    answer.}
    \label{fig:headfigure}
\end{figure}

Large language models (LLMs) have made significant progress in general
language understanding and generation \cite{bang2023multitask}.
However, in scenarios that require precise and dynamic knowledge, they still
suffer from outdated knowledge and factual errors \cite{li2023large,cao2020factual,he2022rethinking,ji2023survey}.
Retrieval-Augmented Generation (RAG) \cite{lewis2020retrieval} improves answer
accuracy by retrieving external passages as evidence.
However, traditional RAG usually represents corpora as independent text
chunks, making it difficult to explicitly model structural relationships among
texts.
Graph Retrieval-Augmented Generation (GraphRAG) \cite{peng2025graph,karpukhin2020dense,izacard2021leveraging} further organizes external
knowledge with graph structures and retrieves relevant evidence through graph
operations such as path search and community detection.
By better capturing relationships among texts, GraphRAG is considered more
advantageous for complex tasks such as multi-hop question answering \cite{liang2025fast}.

The retrieval ability of GraphRAG largely depends on the knowledge graph
constructed from textual corpora.
Connectivity is an important factor in graph quality, as better connectivity
is helpful for the aggregation and propagation of cross-document evidence, leading
to more comprehensive retrieval results \cite{xiang2025use}.
To establish entity connections across text chunks, many existing methods
merge nodes with the same surface name extracted from different texts into a
single node \cite{peng2025graph,guo2024lightrag}.
This strategy is simple and effective, but it overlooks the widespread polysemy
in real-world corpora.
This issue can be particularly pronounced in private corpora, such as internal
corporate reports, where distinct individuals or locations may share the same name.
When same-name entities refer to different real-world concepts, node merging
introduces incorrect associations.
As shown in Figure~\ref{fig:headfigure}, ``Manchester'' may refer to both a
city in England and a city in New Hampshire.
Once these entities are merged, the retrieval process may
retrieve texts and relations from different concepts at the same time, introducing same-name
entity noise and leading to inaccurate answers.
Although such incorrect merging is common in GraphRAG, its
impact on performance has not been sufficiently studied.

\begin{figure*}[t]
    \centering
    \includegraphics[width=\textwidth]{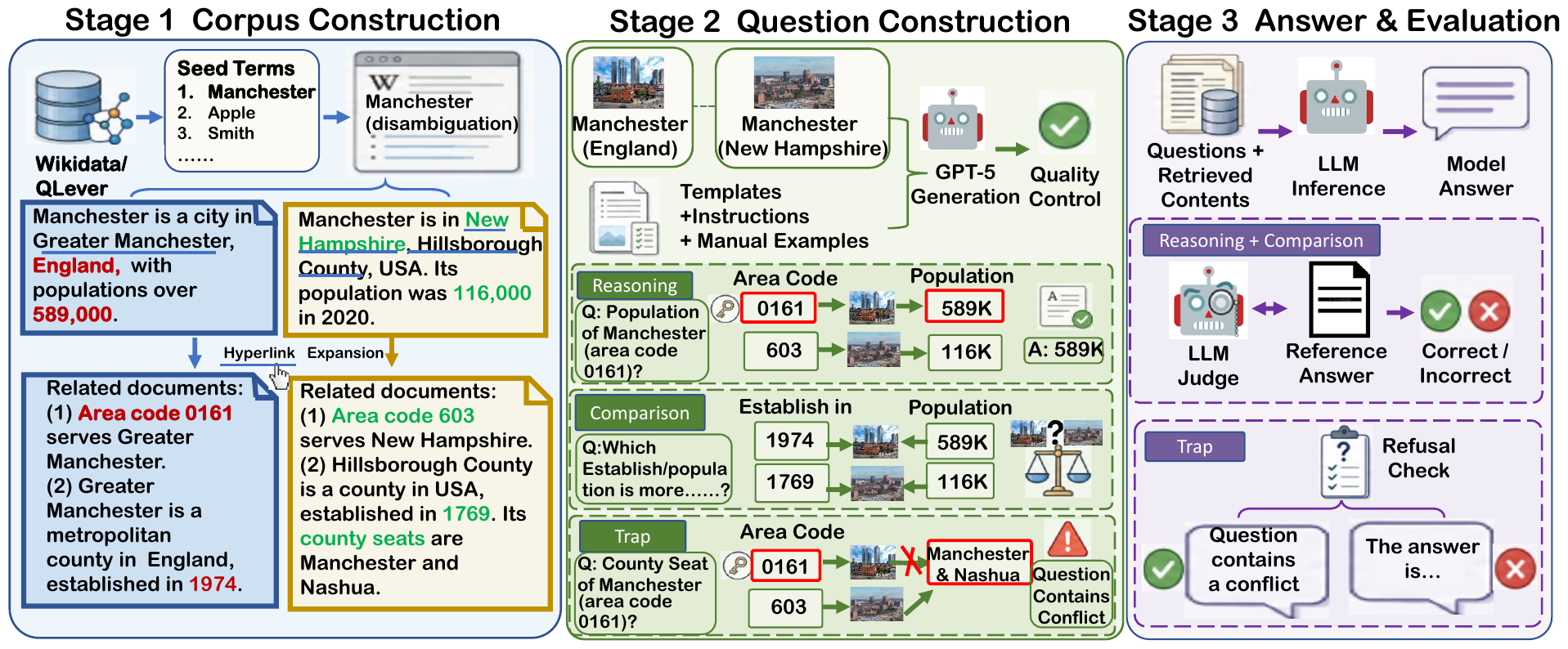}
    \caption{Illustration of corpus collection, question construction, and evaluation.}
    \label{fig:dataflow}
\end{figure*}

\begin{figure}[t]
    \centering
    \includegraphics[width=\columnwidth]{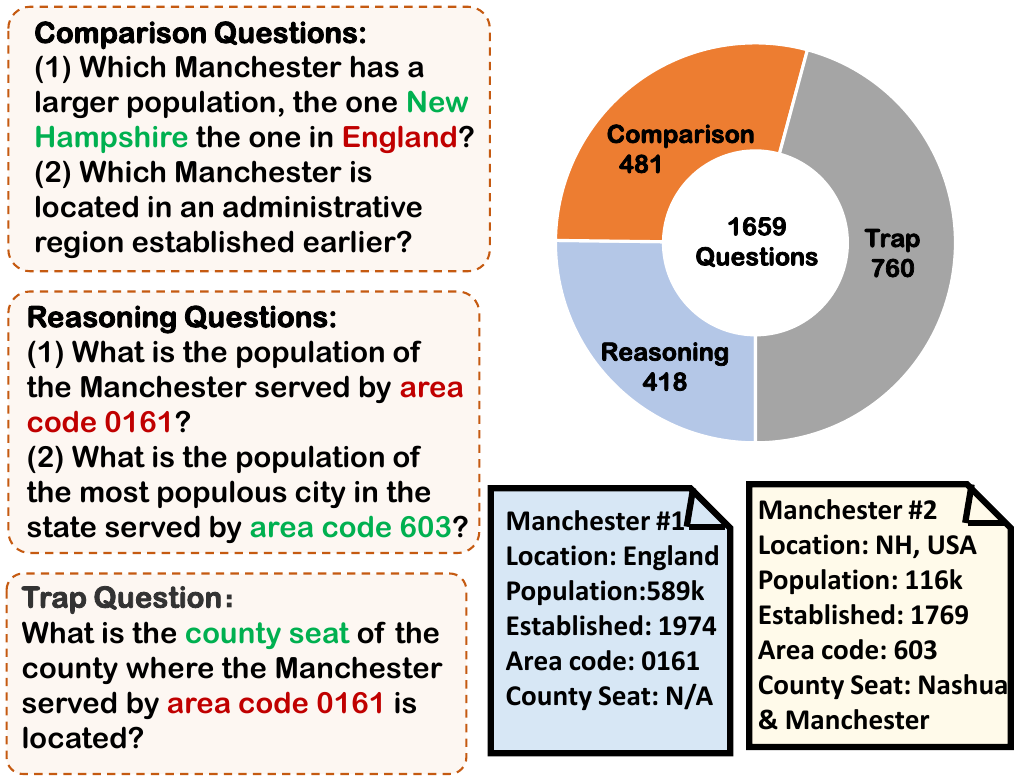}
    \caption{Examples of question composition and distribution of question types.}
    \label{fig:data-composition}
\end{figure}

We introduce PolysemyQA, a question answering (QA) benchmark for GraphRAG in
polysemous settings. We use Wikipedia disambiguation pages to collect texts
because these pages naturally group distinct entities sharing a name.
Systems must retrieve evidence and answer reasoning, comparison, and trap
questions over corpora rich in same-name entities. This tests how they handle
polysemy during graph construction, retrieval, and generation.
We evaluate multiple representative GraphRAG methods on PolysemyQA. Experimental
results show that existing GraphRAG methods face clear challenges under polysemy:
their performance drops compared with conventional question answering
settings, and they do not consistently outperform simple text-based retrieval methods on all tasks.
This suggests that polysemy may weaken the benefits of graph structures and become
a potential factor affecting the reliability of GraphRAG.

One way to mitigate same-name entity noise is to rerank retrieved nodes
and select those most relevant to the question. However, even a perfect
node ranking cannot separate relevant facts from noise within a single node.
Building on this observation, we propose DeNoM
(\textbf{De}coupling-based \textbf{No}ise \textbf{M}itigation), a plug-in that decouples mixed entity
knowledge to enable finer-grained noise filtering.
To distinguish concepts merged under the same name, DeNoM applies hierarchical
clustering \cite{murtagh2012algorithms} to the entity descriptions generated
for each node during graph construction. It assigns each cluster and its
associated knowledge to a separate node. These fine-grained nodes allow
previously mixed relevant and irrelevant knowledge to be filtered independently.
We explore graph-based, discriminative, and generative methods that use the
question context to filter irrelevant same-name entity knowledge from the
retrieved subgraph. Experimental results show that
DeNoM consistently improves the performance of multiple existing GraphRAG methods
on PolysemyQA while also boosting their performance on general question answering
benchmarks such as HotpotQA, 2WikiMultihopQA, and MuSiQue.

Our main contributions are as follows:

\begin{itemize}
\item We systematically study how same-name entity noise affects QA in
GraphRAG. We show how merging nodes by name can introduce incorrect
associations and prevent node-level filters from separating relevant
facts from noise.

\item We introduce PolysemyQA, a benchmark for evaluating GraphRAG under
polysemy. Its three question types assess reasoning, comparison, and
evidence attribution across same-name entities.

\item Motivated by these findings, we propose DeNoM, a plug-in that
mitigates same-name entity noise through knowledge decoupling. DeNoM
improves QA accuracy across multiple GraphRAG methods on PolysemyQA while
maintaining or improving accuracy on general QA benchmarks.
\end{itemize}

\begin{figure*}[t]
    \centering
    \includegraphics[width=\textwidth]{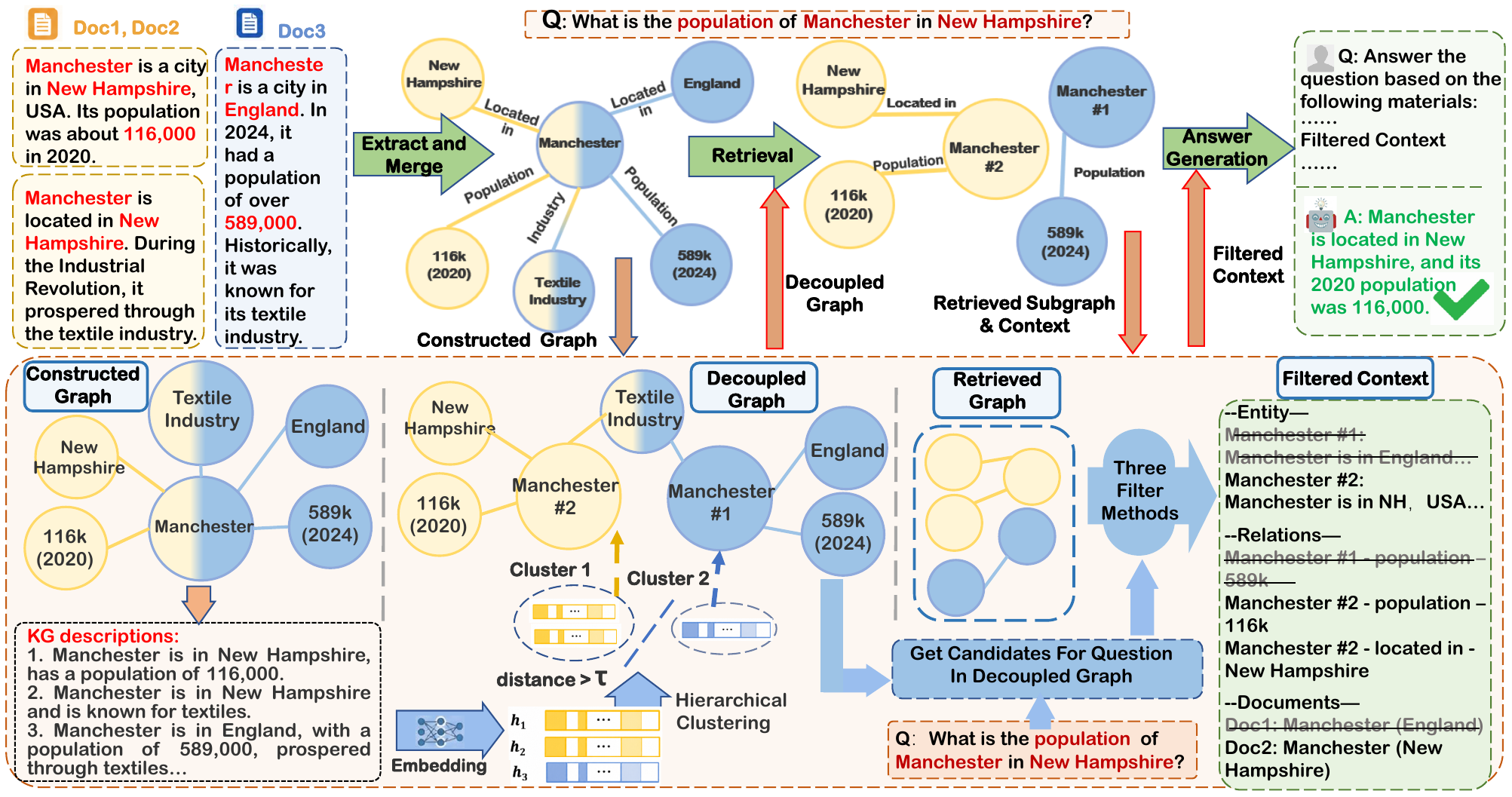}
    \caption{Overview of DeNoM. Decoupling mixed knowledge into independently
    selectable nodes allows DeNoM to retain evidence about Manchester,
    New Hampshire, and filter out evidence about Manchester, England.}
    \label{fig:mainmethod}
\end{figure*}

\begin{figure*}[t]
    \centering
    \includegraphics[width=\textwidth]{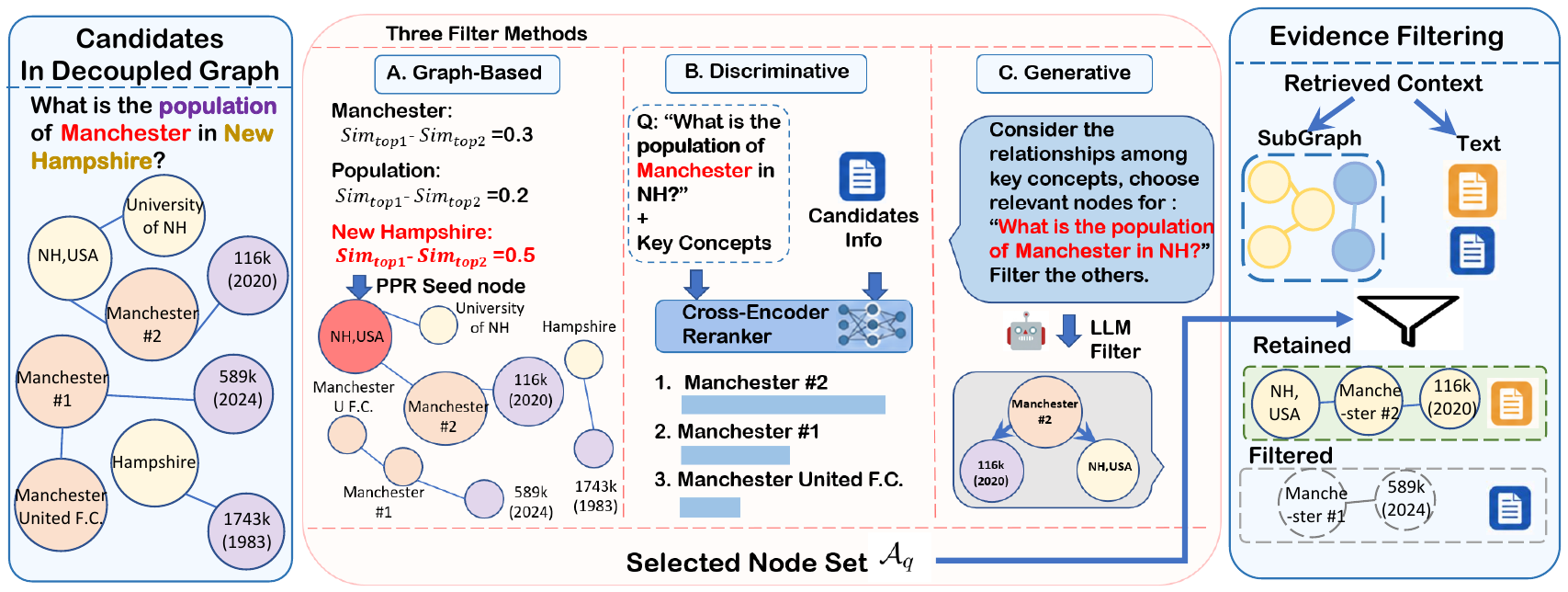}
    \caption{Comparison of three filtering methods. Each method selects nodes
    from candidate sets associated with key concepts in the question and uses
    the selected nodes to filter retrieved evidence.}
    \label{fig:threemethods}
\end{figure*}

\section{Related Work}

\textbf{Graph Retrieval-Augmented Generation (GraphRAG)} organizes external
knowledge into graphs to support LLMs in complex QA.
Graph construction is a key design choice \cite{peng2025graph}.
Methods use explicit entity-relation graphs \cite{gutierrez2024hipporag,zhu2025knowledge,guo2024lightrag,edge2024local},
simplified graphs without explicit entity relations \cite{sarthi2024raptor,zhuang2025linearrag},
or specialized graphs tailored to retrieval needs \cite{hu2026cog,feng2026hyper}.
They retrieve communities hierarchically, traverse graphs \cite{edge2024local,wang2502archrag},
or retrieve entities and relations directly \cite{guo2024lightrag}.
However, existing GraphRAG studies have not systematically examined the impact of incorrectly merging same-name entities.

\textbf{Question Answering Benchmarks} commonly assess retrieval and reasoning
in RAG systems.
HotpotQA \cite{yang2018hotpotqa}, 2WikiMultiHopQA \cite{ho2020constructing},
and MuSiQue \cite{trivedi2022musique} require multi-hop evidence integration
across documents or reasoning steps.
AmbigQA \cite{min2020ambigqa} and AmbigDocs \cite{leeambigdocs} study whether models can give answers covering multiple
possible interpretations when the user intent
is ambiguous. Whether same-name entity confusion in the corpus
affects retrieval-augmented QA, when user descriptions are already clear ,remains
underexplored.

\textbf{Entity Ambiguity in Knowledge Graphs.} Entity resolution and
coreference resolution \cite{christophides2020overview,liu2023brief} examine
whether records or mentions refer to the same entity. Entity disambiguation
uses context to determine which entity a mention denotes \cite{hoffart2011robust}.
Entity linking maps mentions to knowledge base entries
\cite{shen2014entity,kolitsas2018end}. Prior work also explores distinct
representations for different entities conflated in a single graph node
\cite{mel2020fondue,wang2026splite}. We study how knowledge organization
helps GraphRAG filter retrieved evidence about same-name entities based
on the question context.

\section{PolysemyQA Dataset Construction}

\subsection{Corpus Collection}

We retrieve the titles of Wikipedia disambiguation pages
\cite{ferragina2010tagme,mendes2011dbpedia} from Wikidata
\cite{vrandevcic2014wikidata} via the QLever API \cite{bast2017qlever}
and refer to them as \emph{seed terms}. Each page lists articles about
distinct real-world entities with identical or highly similar names.
We call these \emph{ambiguous articles} and retrieve their body text via
the Wikipedia API. Together, these articles form the polysemous environment
studied in this paper.

To support reasoning across related entities, we further collect
\emph{linked articles} by following hyperlinks in the body text of each
ambiguous article.

\subsection{Question Design and Evaluation}
\label{sec:question-design}

To contrast the attributes of same-name entities, we randomly sample two
ambiguous articles under the same seed term to generate questions.
We manually design templates and examples for each ambiguity type and use
them as few-shot demonstrations. These demonstrations guide GPT-5
\cite{singh2025openai} in generating questions from the sampled articles
and their linked articles.
Appendix~\ref{app:prompts} provides representative prompts for question construction.
Figure~\ref{fig:dataflow} illustrates the construction and evaluation process.

\textbf{Reasoning questions} test whether models can identify the target among
same-name entities and reason about its attributes or linked entities.
We typically specify a distinguishing attribute unique to the target and,
where possible, query an attribute comparable across both entities.
For example, an
area code can identify a specific ``Manchester'' before querying its population.

\textbf{Comparison questions} test whether models can correctly associate
attributes and relations with distinct same-name entities. We require
comparisons of a shared attribute across the two entities themselves or
their respective linked entities.
For example, we can compare the populations of two cities named Manchester
or the founding years of their respective counties.

\textbf{Trap questions} test whether same-name entity noise causes models to
incorrectly attribute facts about one entity to another. We use a
distinguishing attribute to identify the target but ask about an attribute
that the corpus documents only for another same-name entity.
For example, area code 0161 identifies Manchester in England, but the
corpus provides county-seat information only for another Manchester.

Of PolysemyQA's 1,659 questions, we reserve 330 as a development set for
hyperparameter selection. The test set contains the remaining 1,329 questions,
including 303 reasoning, 366 comparison, and 660 trap questions under different seed terms.
Figure~\ref{fig:data-composition} shows examples and the overall distribution
of question types. Appendix~A describes dataset statistics and quality control,
including how we verify that each descriptor uniquely identifies its target.

An LLM judge \cite{zheng2023judging} compares model outputs with reference
answers. For trap questions, we evaluate whether models correctly identify
conflicts in evidence attribution.
Appendix~D reports agreement with human judgments.

\section{DeNoM Framework}

\subsection{Decoupling-based Noise Filtering}

Retaining a node that conflates same-name entities may introduce noise, while
removing it may discard relevant evidence. As shown in
Figure~\ref{fig:mainmethod}, DeNoM uses entity descriptions generated during
graph construction to decouple mixed knowledge into independently selectable
nodes, enabling finer-grained filtering based on the question context.

Entity descriptions usually contain key attributes and contextual information
from the original text. Descriptions of the same entity tend to be semantically
similar across text chunks, while those of different entities with the same
name often reflect distinct attributes and contexts. For a same-name node $v$,
let $D_v=\{d_i\}_{i=1}^{n_v}$ denote its descriptions from different text
chunks. We embed each description as $z_i=f_{\mathrm{emb}}(d_i)$ and apply
hierarchical clustering \cite{murtagh2012algorithms} to the resulting vectors.
The distance between two clusters is defined as
\begin{equation}
\Delta(C_a,C_b)=1-\frac{1}{|C_a||C_b|}
\sum_{i\in C_a}\sum_{j\in C_b}\cos(z_i,z_j).
\label{eq:cluster-distance}
\end{equation}
We repeatedly merge the closest pair of clusters while their distance is below
the threshold $\tau$. We assign each final cluster's descriptions, attributes,
relations, and source text chunks to an independent node, yielding the
decoupled graph $G'$. DeNoM can then filter out noise while preserving
relevant evidence from the same original node.

Given a question $q$, the GraphRAG baseline retrieves a subgraph from the
decoupled graph $G'$. Let $\mathcal{C}^{\mathrm{ret}}_q$ denote the context
initially retrieved with it. DeNoM uses the question context and node
associations to select relevant nodes and filter retrieved content.
Specifically, an LLM extracts $r$ key concepts from $q$, each used to retrieve
a group of Top-$k$ candidates from $G'$. Despite similar names, their
descriptions and knowledge may concern distinct concepts. DeNoM selects from
each group the node most relevant to $q$ and the corresponding concept. We
express this selection as
\begin{equation}
\mathcal{A}_q=
\mathop{\mathrm{Select}}\nolimits
\left(q,\{\mathcal{N}_i\}_{i=1}^{r}\right),
\label{eq:denom-selection}
\end{equation}
where $\{\mathcal{N}_i\}_{i=1}^{r}$ denotes the candidate sets retrieved for
the key concepts and $\mathcal{A}_q$ the selected node set. Since GraphRAG retrieval
can rely on structural associations, semantic matching, or contextual
reasoning. Section~4.2 details the corresponding graph-based, discriminative,
and generative filters.

The selected nodes determine which evidence to retain. Let
$\mathcal{I}(u)$ denote the attributes, relations, and textual evidence
associated with node $u$. The final context is
\begin{equation}
\widetilde{\mathcal{C}}_q=
\mathcal{C}^{\mathrm{ret}}_q\cap
\bigcup_{u\in\mathcal{A}_q}\mathcal{I}(u).
\label{eq:denom-context-filtering}
\end{equation}
These associations translate node selection into evidence filtering.
Decoupling lets DeNoM filter previously mixed knowledge independently,
retaining only retrieved evidence linked to selected nodes. DeNoM passes
$\widetilde{\mathcal{C}}_q$ to the answer generator to reduce interference
from irrelevant same-name entities.

\newcommand{\scoregain}[2]{#1~\textbf{(+#2)}}

\begin{table*}[t]
    \centering
    {\small
    \setlength{\tabcolsep}{1pt}
    \begin{tabular*}{\textwidth}{@{\extracolsep{\fill}}l|ccc|cccc@{}}
        \toprule
        \raisebox{-0.5\normalbaselineskip}[0pt][0pt]{Method} &
        \multicolumn{3}{c|}{General QA Datasets} &
        \multicolumn{4}{c}{PolysemyQA} \\
        \cline{2-4}\cline{5-8}
        & \rule{0pt}{10pt}HotpotQA & 2WikiMultihopQA & MuSiQue & Reasoning & Comparison & Trap & Overall \\
        \midrule
        NaiveRAG & 62.2 & 31.0 & 19.6 & 50.83 & 44.54 & 18.03 & 32.81 \\
        BM25 & 60.4 & 33.4 & 19.0 & 56.10 & 46.17 & 20.45 & 35.66 \\
        MS-GraphRAG & 61.6 & 32.4 & 20.2 & 41.92 & 35.25 & 18.93 & 28.67 \\
        HippoRAG & 66.0 & 40.6 & 20.6 & 54.47 & 34.70 & 15.15 & 29.50 \\
        RAPTOR & 59.2 & 33.2 & 18.8 & 28.71 & 31.42 & 25.45 & 27.84 \\
        Cog-RAG & 63.6 & 35.6 & 19.2 & 34.32 & 31.97 & 12.27 & 22.72 \\
        HyperRAG & 61.6 & 36.0 & 18.4 & 29.70 & 28.69 & 18.33 & 23.78 \\
        \midrule
        LightRAG & 69.6 & 40.4 & 26.4 & 41.58 & 40.15 & 13.03 & 27.01 \\
        DeNoM-LightRAG & \scoregain{70.2}{0.6} & \scoregain{46.8}{6.4} & \scoregain{27.8}{1.4} & \scoregain{55.12}{13.54} & \scoregain{45.90}{5.75} & \scoregain{23.18}{10.15} & \scoregain{36.72}{9.71} \\
        KG2RAG & 65.4 & 33.2 & 20.8 & 49.83 & 36.34 & 23.48 & 33.03 \\
        DeNoM-KG2RAG & \scoregain{71.0}{5.6} & \scoregain{41.4}{8.2} & \scoregain{24.0}{3.2} & \scoregain{56.43}{6.60} & \scoregain{40.98}{4.64} & \scoregain{28.33}{4.85} & \scoregain{38.22}{5.19} \\
        LinearRAG & 65.2 & 38.6 & 21.2 & 57.42 & 42.62 & 17.72 & 33.63 \\
        DeNoM-LinearRAG & \scoregain{75.2}{10.0} & \scoregain{45.0}{6.4} & \scoregain{30.0}{8.8} & \scoregain{64.02}{6.60} & \scoregain{50.27}{7.65} & \scoregain{19.09}{1.37} & \scoregain{37.92}{4.29} \\
        \bottomrule
    \end{tabular*}
    }
    \caption{QA accuracy (\%) on general QA subsets and PolysemyQA. Parentheses
    show gains over each base method in percentage points. Overall combines
    all three question types.}
    \label{tab:main-results}
    \label{tab:general-datasets}
\end{table*}
\subsection{Filtering Methods}

We instantiate $\mathrm{Select}$ in Equation~\ref{eq:denom-selection} with
three filtering methods. Figure~\ref{fig:threemethods} illustrates how the
three methods select
nodes for evidence filtering.

Let $c_i$ denote the $i$-th key concept in $q$, $\mathcal{N}_i$ its candidate
node set, and $x_u$ the name, description, and associated context of candidate
node $u$.

\textbf{Graph-algorithm-based filtering.} Structural associations let a
high-confidence candidate guide filtering in lower-confidence groups. For each
$c_i$, let $s_1(i)$ and $s_2(i)$ be the highest and second-highest similarity
scores in $\mathcal{N}_i$, respectively. Their gap is
\begin{equation}
\delta_i=s_1(i)-s_2(i).
\label{eq:confidence-gap}
\end{equation}
We choose the candidate group with the largest gap and use its top-ranked node
$u^\star$ as a high-confidence seed for Personalized PageRank
\cite{page1999pagerank}. The score for each candidate $u$ reflects its
structural association with the seed and is given by
\begin{equation}
s_{\mathrm{graph}}(u)=\mathrm{PPR}(u\mid G',u^\star).
\label{eq:graph-filtering}
\end{equation}
We retain the highest-scoring nodes in groups to form
$\mathcal{A}_q^{\mathrm{graph}}$.

\textbf{Discriminative deep-model-based filtering.} We use the semantic
matching ability of a pretrained cross-encoder reranker
\cite{dejean2024reranker} to assess the relevance of candidate knowledge to
the question and key concept across private or domain-specific corpora. For
each $u\in\mathcal{N}_i$, it jointly encodes $q$, $c_i$, and $x_u$ to capture
fine-grained semantic relations between the node description and question
constraints. The resulting score is
\begin{equation}
s_{\mathrm{disc}}(u\mid q,c_i)=\mathrm{Rerank}(q,c_i,x_u).
\label{eq:discriminative-filtering}
\end{equation}
We retain the highest-scoring nodes in groups to form
$\mathcal{A}_q^{\mathrm{disc}}$.

\textbf{Generative deep-model-based filtering.} We use an LLM's contextual
understanding and reasoning to filter candidate knowledge. The LLM receives
the full question $q$, all key concepts, and the information $x_u$ for each
concept's Top-$k$ candidates. We prompt it to decide what to retain by
considering how key concepts relate to one another and to candidate knowledge.
The retained set is
\begin{equation}
\begin{array}{@{}l@{}}
\mathcal{A}_q^{\mathrm{gen}}=\\
\quad\left\{
\mathrm{LLMSelect}\left(q,c_i,\{x_u\mid u\in\mathcal{N}_i\}\right)
\right\}_{i=1}^{r}.
\end{array}
\label{eq:generative-filtering}
\end{equation}

Depending on the method, $\mathcal{A}_q$ is $\mathcal{A}_q^{\mathrm{graph}}$,
$\mathcal{A}_q^{\mathrm{disc}}$, or $\mathcal{A}_q^{\mathrm{gen}}$. Following
Equation~\ref{eq:denom-context-filtering}, DeNoM retains only the retrieved
attributes, relations, and textual evidence associated with the selected nodes
and passes the filtered context to the answer generator.

\section{Experiments}

\subsection{Experimental Setup}

We evaluate eight GraphRAG methods. MS-GraphRAG \cite{edge2024local},
HippoRAG \cite{gutierrez2024hipporag}, LightRAG \cite{guo2024lightrag}, and
KG2RAG \cite{zhu2025knowledge} build entity-relation graphs.
RAPTOR \cite{sarthi2024raptor} and LinearRAG \cite{zhuang2025linearrag}
build simplified graphs without explicit relations.
Cog-RAG \cite{hu2026cog} and HyperRAG \cite{feng2026hyper} use specialized
structures such as hypergraphs and dual-layer graphs.
Our text-based RAG baselines are NaiveRAG with dense vector retrieval and
BM25. We evaluate DeNoM as a plug-in for LightRAG, KG2RAG, and LinearRAG.
For methods that omit entity descriptions by default, we generate them
during graph construction using the same prompt.

Following settings in prior work, we use GPT-4o-mini \cite{achiam2023gpt4}
 for generation and bge-reranker-v2-m3 \cite{chen2024m3}
for reranking. We cap the generation context at 30K tokens and
use each official retrieval settings by default.
We tune DeNoM on PolysemyQA's development set and report accuracy on 
test set. We set clustering threshold $\tau=0.25$ and candidate number
$k=20$. All methods share the same generation and evaluation prompts.

\begin{table}[t]
    \centering
    \setlength{\tabcolsep}{1pt}
    {\small
    \resizebox{\columnwidth}{!}{%
    \begin{tabular}{@{}llcccc@{}}
        \toprule
        \begin{tabular}[c]{@{}l@{}}Base\\method\end{tabular} &
        Method &
        \makebox[3.3em][c]{Reason.} & \makebox[3.3em][c]{Comp.} & \makebox[3.3em][c]{Trap} & \makebox[3.3em][c]{Overall} \\
        \midrule
        LightRAG & Original & 41.58 & 40.15 & 13.03 & 27.01 \\
        & LELA & 42.24 & 36.61 & 11.52 & 25.43 \\
        & RAISED & 46.20 & 35.25 & 16.21 & 28.29 \\
        \cmidrule(lr){2-6}
        & DeNoM-Graph & 49.17 & \textbf{48.36} & \textbf{23.94} & 36.42 \\
        & DeNoM-Disc & 50.50 & 46.99 & 22.12 & 35.44 \\
        & DeNoM-Gen & \textbf{55.12} & 45.90 & 23.18 & \textbf{36.72} \\
        \midrule
        KG2RAG & Original & 49.83 & 36.34 & 23.48 & 33.03 \\
        & LELA & 50.50 & 32.24 & 16.21 & 28.44 \\
        & RAISED & 46.86 & 37.16 & 22.12 & 31.90 \\
        \cmidrule(lr){2-6}
        & DeNoM-Graph & 55.77 & 46.17 & 27.26 & 38.97 \\
        & DeNoM-Disc & 54.46 & \textbf{47.54} & \textbf{31.06} & \textbf{40.93} \\
        & DeNoM-Gen & \textbf{56.43} & 40.98 & 28.33 & 38.22 \\
        \midrule
        LinearRAG & Original & 57.42 & 42.62 & 17.72 & 33.63 \\
        & LELA & 58.42 & 34.15 & 15.45 & 30.40 \\
        & RAISED & 50.82 & 43.44 & 12.88 & 29.94 \\
        \cmidrule(lr){2-6}
        & DeNoM-Graph & 61.38 & 44.54 & 18.94 & 35.67 \\
        & DeNoM-Disc & 61.06 & 46.72 & 18.03 & 35.74 \\
        & DeNoM-Gen & \textbf{64.02} & \textbf{50.27} & \textbf{19.09} & \textbf{37.92} \\
        \bottomrule
    \end{tabular}%
    }
    }
    \caption{PolysemyQA accuracy (\%). DeNoM uses graph-based (Graph),
    discriminative (Disc), or generative (Gen) filtering. Best per group
    and metric in bold.}
    \label{tab:filtering-methods}
\end{table}

\subsection{Main Results}

Table~\ref{tab:main-results} reports accuracy on PolysemyQA and the sampled
subsets of HotpotQA, 2WikiMultiHopQA, and MuSiQue used in prior work
\cite{2023Interleaving}. Several GraphRAG methods outperform text-based
baselines on general QA tasks. On PolysemyQA, most fail to keep this advantage
and several fall below both text-baselines, suggesting that polysemy may weaken
 benefits of graph structure. To control for question type and difficulty,
Appendix~C compares performance on the same PolysemyQA questions with and
without same-name distractors. On reasoning and comparison questions, methods
using explicit entity-relation graphs or sentence-level evidence, such as
HippoRAG, LightRAG, and LinearRAG, generally perform better, suggesting that
structured evidence remains useful under polysemy. Most GraphRAG methods
struggle with trap questions, suggesting that incorrect merging may undermine
answer reliability. RAPTOR, which organizes only text chunks, is less affected.

DeNoM improves accuracy for all three base methods on every question type.
Decoupling makes mixed knowledge independently selectable, enabling
finer-grained filtering of same-name entity noise based on the question
context. The gains suggest less interference in reasoning and comparison and
fewer errors when evidence about same-name entities conflicts. The enhanced
graph methods approach or surpass text-based baselines on multiple metrics,
largely regaining their advantage. Since DeNoM targets same-name entity noise,
this recovery suggests that such noise contributes substantially to the
performance drop. The case study in Appendix~E illustrates how DeNoM decouples
mixed knowledge and filters out evidence about other same-name entities.

DeNoM maintains or improves accuracy on general QA tasks, suggesting that noise
filtering also helps when ambiguity is less prominent.

\begin{table}[t]
    \centering
    \setlength{\tabcolsep}{2pt}
    {\small
    \resizebox{\columnwidth}{!}{%
    \begin{tabular}{@{}cccccc@{}}
        \toprule
        \shortstack{Noise\\Filtering} & \shortstack{Knowledge\\Decoupling} &
        Reason. & Comp. & Trap & Overall \\
        \midrule
        $\times$ & $\times$ & 41.58 & 40.15 & 13.03 & 27.01 \\
        $\surd$ & $\times$ & 53.47 & 42.90 & 22.27 & 35.06 \\
        $\times$ & $\surd$ & 49.17 & \textbf{46.72} & 16.67 & 32.36 \\
        $\surd$ & $\surd$ & \textbf{55.12} & 45.90 & \textbf{23.18} & \textbf{36.72} \\
        \bottomrule
    \end{tabular}%
    }
    }
    \caption{DeNoM-LightRAG ablation on PolysemyQA. Best accuracy (\%) per
    column in bold.}
    \label{tab:ablation-large}
\end{table}

\subsection{Comparison of Noise Filtering Methods}

Table~\ref{tab:filtering-methods} compares DeNoM's graph, discriminative,
and generative filtering strategies. Entity linking is widely used to map
textual mentions to knowledge graph entities. To assess its effectiveness
in GraphRAG under polysemy, we also include LELA~\cite{haffoudhi2026lela}
and RAISED~\cite{polat2026select} as representative baselines.

All three variants improve overall accuracy for each base method. Generative
filtering consistently yields the largest gains on reasoning questions. On
comparison and trap questions, rankings vary, but all variants outperform their
base methods. We use generative filtering by default because reasoning
questions better reflect typical user needs.

On the original graphs, LELA and RAISED yield inconsistent gains and sometimes
reduce accuracy. Appendix~\ref{app:entity-linking} explores why and tests
whether restructuring their candidate nodes through knowledge decoupling
improves QA.

\subsection{Ablation Study}

\subsubsection{Effects of Knowledge Granularity and Noise Filtering}

Table~\ref{tab:ablation-large} shows that both filtering and decoupling
independently improve LightRAG's accuracy. With filtering held fixed,
decoupling further improves accuracy across all three question types by
enabling finer-grained noise filtering. Appendix~\ref{app:distractor-impact}
further analyzes these gains. Decoupling alone yields the highest comparison
accuracy. Fewer incorrect associations may help distinguish the entities'
attributes and relations. Adding filtering slightly lowers comparison
accuracy, as discussed in Appendix~\ref{app:same-name-comparisons}.
Nevertheless, DeNoM achieves the highest overall accuracy.
Appendix~\ref{app:additional-ablations} reports ablations on other baselines.

\begin{table}[t]
    \centering
    \setlength{\tabcolsep}{0.5pt}
    {\small
    \resizebox{\columnwidth}{!}{%
    \begin{tabular}{@{}clcccc@{}}
        \toprule
        \begin{tabular}[c]{@{}l@{}}Base\\method\end{tabular} &
        \begin{tabular}[c]{@{}l@{}}Reorganization\\method\end{tabular} &
        \makebox[3.3em][c]{Reason.} & \makebox[3.3em][c]{Comp.} & \makebox[3.3em][c]{Trap} & \makebox[3.3em][c]{Overall} \\
        \midrule
        & Original & 41.58 & 40.15 & 13.03 & 27.01 \\
        LightRAG & Clustering-based & \textbf{55.12} & 45.90 & 23.18 & 36.72 \\
        & LLM-based & 53.13 & \textbf{46.45} & \textbf{26.97} & \textbf{38.30} \\
        & SplitE & 52.14 & 37.15 & 21.67 & 32.88 \\
        \midrule
        & Original & 49.83 & 36.34 & 23.48 & 33.03 \\
        KG2RAG & Clustering-based & \textbf{56.43} & 40.98 & \textbf{28.33} & 38.22 \\
        & LLM-based & 55.77 & \textbf{43.99} & 27.73 & \textbf{38.60} \\
        & SplitE & 51.16 & 35.52 & 23.03 & 32.88 \\
        \midrule
        & Original & 57.42 & 42.62 & 17.72 & 33.63 \\
        LinearRAG & Clustering-based & 64.02 & \textbf{50.27} & 19.09 & \textbf{37.92} \\
        & LLM-based & \textbf{65.35} & 46.17 & \textbf{20.00} & 37.55 \\
        & SplitE & 61.72 & 44.26 & 13.94 & 33.18 \\
        \bottomrule
    \end{tabular}%
    }
    }
    \caption{Effect of knowledge reorganization on PolysemyQA accuracy (\%).
    Original denotes the unmodified base method. Best per group and metric in bold.}
    \label{tab:decoupling-methods}
\end{table}

Table~\ref{tab:decoupling-methods} compares knowledge reorganization methods
with generative filtering held fixed. We implement knowledge decoupling through
hierarchical clustering of entity descriptions or LLM-based reasoning. The LLM
uses graph structure and source texts to split nodes representing multiple
concepts. This black-box approach may better reflect human judgment but offers
inconsistent gains at much higher computational cost than clustering. We
therefore use hierarchical clustering by default. For comparison, we adapt
SplitE~\cite{wang2026splite}, a knowledge graph embedding method, using
neighboring nodes to distinguish different meanings of a single node. SplitE
yields inconsistent gains over the original methods and lower overall accuracy
than both our implementations.

\subsubsection{Hyperparameter Analysis}

\begin{figure}[t]
    \centering
    \includegraphics[width=\columnwidth]{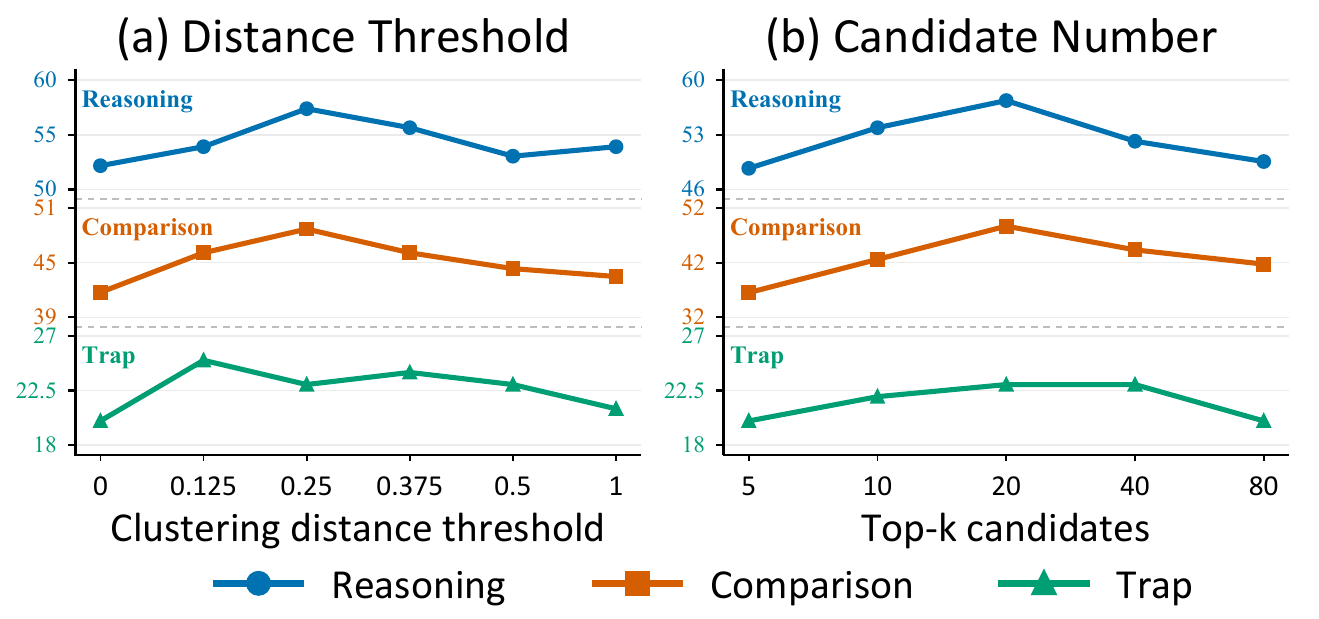}
    \caption{Effects of $\tau$ and $k$ on QA accuracy (\%).}
    \label{fig:ablation}
\end{figure}

Figure~\ref{fig:ablation} shows how the clustering threshold $\tau$ and
number of candidates $k$ affect QA accuracy on PolysemyQA's development
set. We use $\tau=0.25$ and $k=20$ by default as they offer the best
overall trade-off between retaining relevant nodes and limiting noise.

\subsection{Knowledge Quality Analysis}

\begin{figure}[t]
    \centering
    \includegraphics[width=\columnwidth]{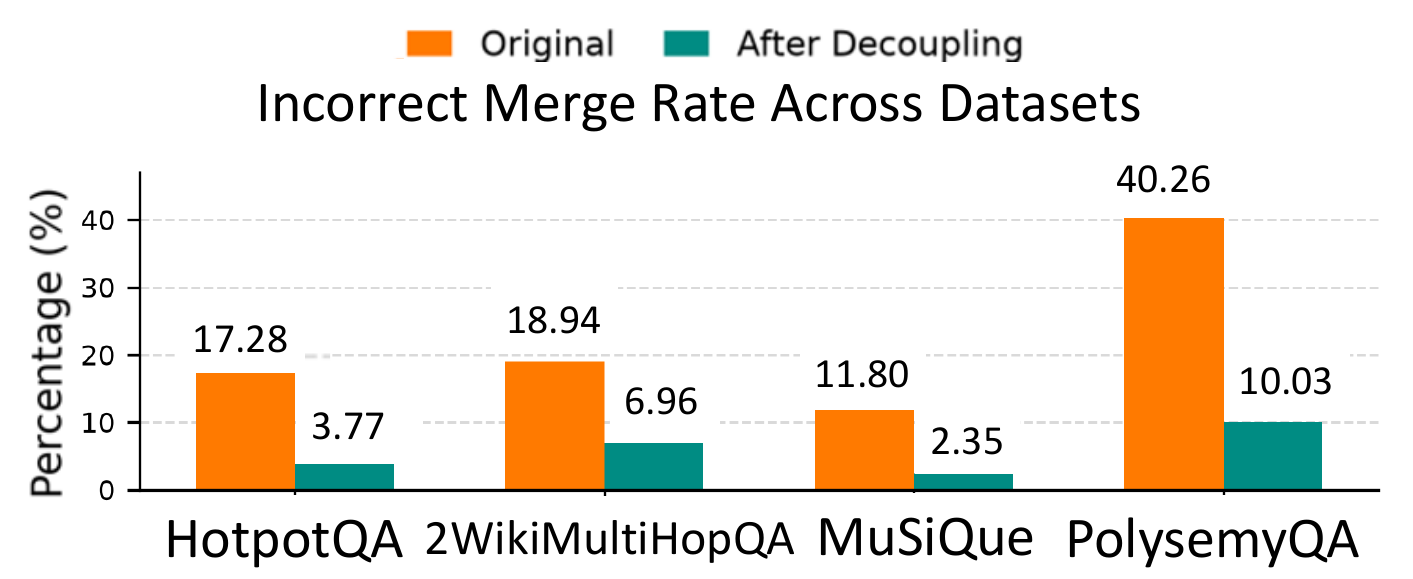}
    \caption{Incorrect merge rate across datasets on LightRAG graph before and after decoupling.}
    \label{fig:graph-quality-rates}
\end{figure}

We use an LLM to identify incorrect node merges in LightRAG graphs.
Figure~\ref{fig:graph-quality-rates} shows that PolysemyQA has the highest
incorrect merge rate, indicating that identical or similar names can lead to
incorrect merges and associations. Decoupling reduces this rate by about 75\%.
Together with the gains from decoupling alone in
Table~\ref{tab:ablation-large}, these findings suggest that incorrect merging
is a key contributor to GraphRAG's performance degradation under polysemy.

Since decoupling can fragment knowledge about a single entity, we evaluate
node splits with GPT-4o-mini. DeNoM achieves 88.59\% precision and 81.33\%
recall.

Decoupling also reduces incorrect merge rates on general QA datasets,
sometimes proportionally more than on PolysemyQA. Incorrectly merged
knowledge may be easier to distinguish in general scenarios, enabling
more effective filtering and helping explain DeNoM's performance gains.
Appendix~\ref{app:retrieval-noise} further analyzes noise in retrieved
text chunks on PolysemyQA.

\section{Conclusion}

We introduce PolysemyQA to systematically evaluate GraphRAG under polysemy
and study how incorrectly merging same-name entities may affect retrieval
and question answering. Our results show that same-name entity noise reduces
the accuracy and reliability of answers generated by GraphRAG. To mitigate
this noise, we propose DeNoM, a plug-in that decouples mixed entity knowledge
into independently selectable nodes for finer-grained filtering based on
the question context.
This method can be integrated into multiple existing GraphRAG baselines.
DeNoM improves QA accuracy on both PolysemyQA and general QA benchmarks.

\section*{Limitations}

The knowledge decoupling and filtering processes in DeNoM introduce additional
computational overhead. Operations that rely on large language models also
require additional model calls, which may increase overall system latency.
How to perform knowledge decoupling and filtering with lower computational
and model invocation costs while maintaining effective noise mitigation
remains an open question for further research.

\bibliography{references}

\appendix
\section{Additional Dataset Construction Details and Statistical Characteristics}

\subsection{Quality Control}

To ensure that PolysemyQA evaluates ambiguity caused by same-name entities in
the corpus rather than ambiguity in user intent, we filter the generated
questions based on the uniqueness of their descriptive constraints.
Specifically, for each question, we require the descriptive constraint in the
question to uniquely identify one target entity among the same-name candidates
in the given corpus.
In other words, the descriptor used in the question must be applicable to only
one candidate entity under the seed term.

For example, ``Manchester in New Hampshire'' is a valid descriptor, because it
uniquely refers to Manchester, New Hampshire in the given corpus.
In contrast, ``Manchester in the United States'' is not a valid descriptor if
the corpus contains multiple Manchester entities located in the United States.
Using such a descriptor would make the user intent ambiguous and the expected answer is no longer unique.
We use a large language model to check all generated questions.
If a descriptor also applies to a distractor entity, we discard the
corresponding question while keeping the corpus unchanged.

Through this filtering process, the user intent in PolysemyQA remains clear.
The task is not to infer which entity the user intends to ask in an
ambiguous question, but to examine whether a system can avoid incorrectly
associating same-name entities when the user has already provided a
sufficiently specific constraint.

We also use Gemini 3 Pro to verify the reference answers to all 1,659 questions
in PolysemyQA. Given each question and its source texts, the model checks
whether the reference answer is consistent with the facts in the texts and
satisfies the constraints in the question. For reasoning and comparison
questions, it checks both the facts underlying the answer and the conclusion
drawn from them. For trap questions, it checks whether the source texts
provide the requested information only for a different entity with the
same name as the target.
To further assess the reliability of the reference answers, we manually
review 20\% of the question--answer pairs.

\subsection{Corpus Scale}

\begin{figure}[t]
    \centering
    \includegraphics[width=\columnwidth]{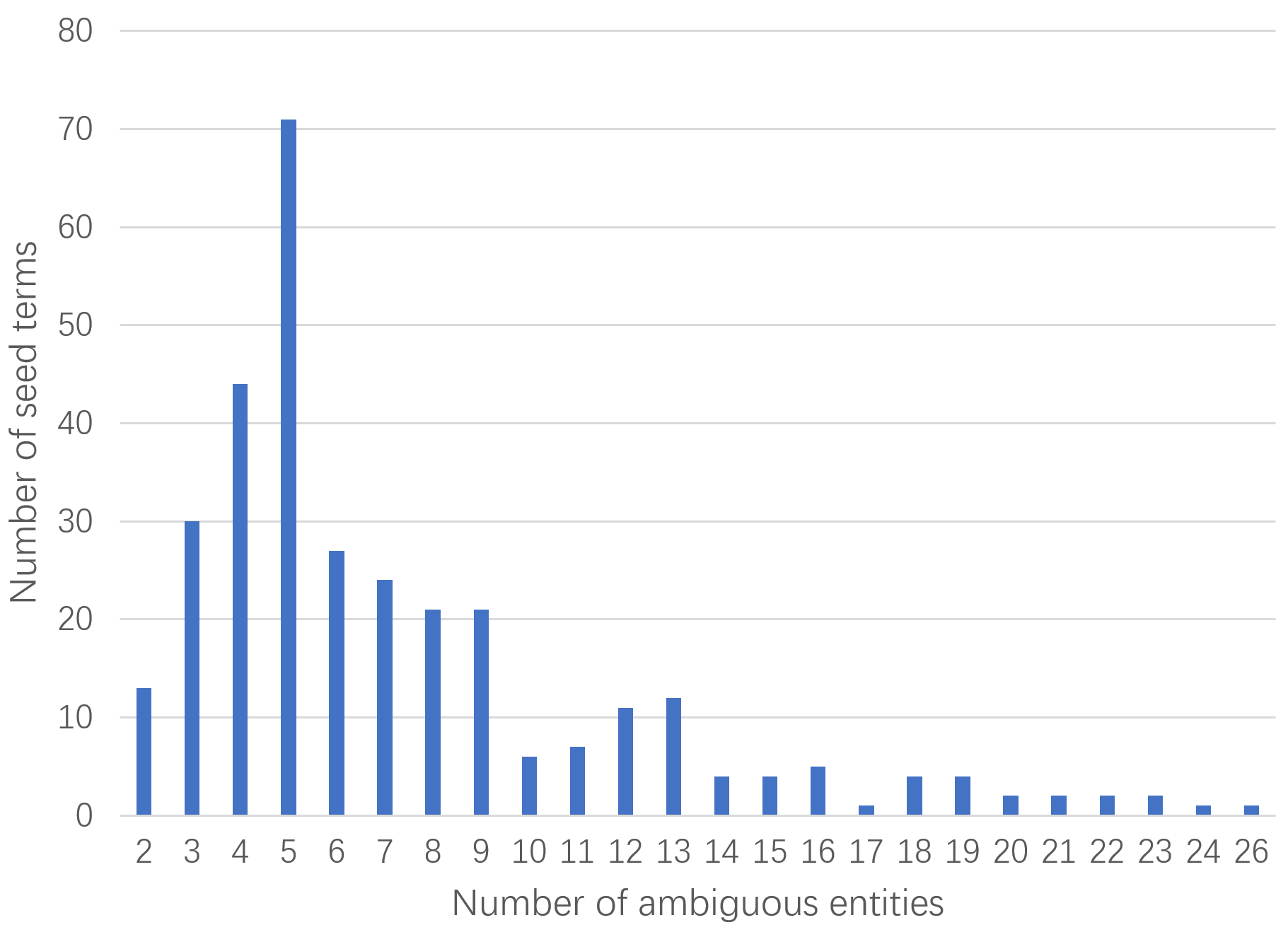}
    \caption{Distribution of ambiguous entities per seed term. The x-axis denotes the number of ambiguous entities
    under a seed term, and the y-axis denotes the number of seed terms with
    that number of ambiguous entities. Seed terms with more than 30 ambiguous
    entities are not shown.}
    \label{fig:seed-number-before}
\end{figure}

The number of ambiguous entities under each seed term shows an approximately
long-tailed distribution: most seed terms contain 2 to 9 ambiguous entities,
while in extreme cases, a single seed term may be associated with up to 116
same-name entities.
Figure~\ref{fig:seed-number-before} shows the distribution of the number of
ambiguous entities under each seed term and the corresponding number of seed
terms.

\begin{figure}[t]
    \centering
    \includegraphics[width=\columnwidth]{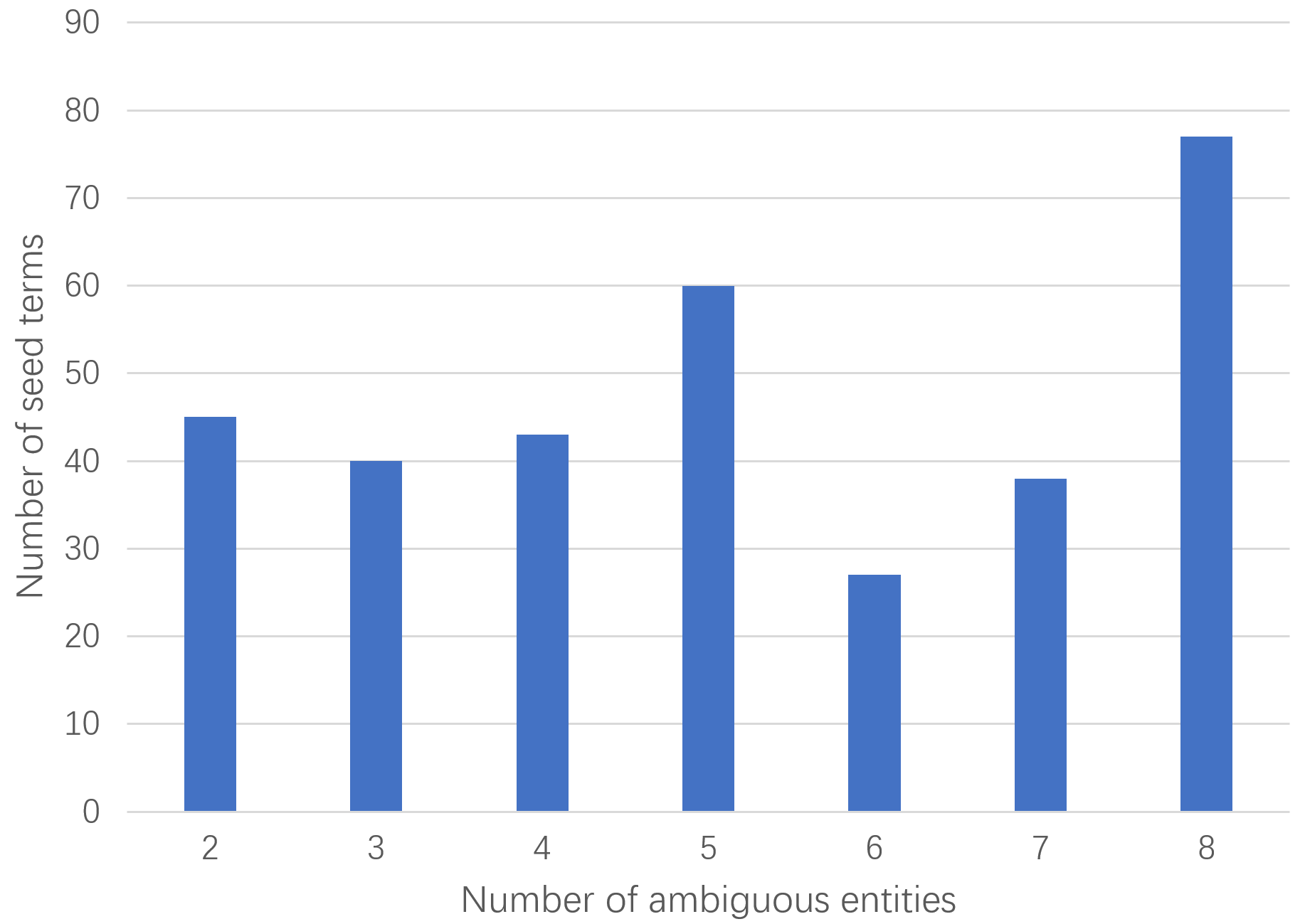}
    \caption{Distribution of ambiguous entities per seed term after
    corpus-scale balancing. The x-axis denotes the number of ambiguous entities
    under a seed term, and the y-axis denotes the number of seed terms with
    that number of ambiguous entities.}
    \label{fig:seed-number-after}
\end{figure}

The focus of this benchmark is to evaluate the system's ability to distinguish
and reason over entity ambiguity, rather than the influence of a small number of
high-frequency seed terms.
Seed terms associated with many ambiguous entities account for only a small
proportion, and their corresponding questions make up a limited portion of the
overall question set.
Therefore, we constrain the number of ambiguous entities keeped under each
seed term, keeping at most eight ambiguous entities.
After applying this constraint, the distribution of ambiguous entities in the
dataset becomes more concentrated: seed terms associated with eight entities
account for the largest proportion, at 23.33\%; those associated with five
entities rank second, at 18.18\%; and those associated with two entities
account for 13.64\%.
The complete distribution is shown in Figure~\ref{fig:seed-number-after}.

\subsection{Analysis of Ambiguity Type Distribution}

\begin{figure}[t]
    \centering
    \includegraphics[width=\columnwidth]{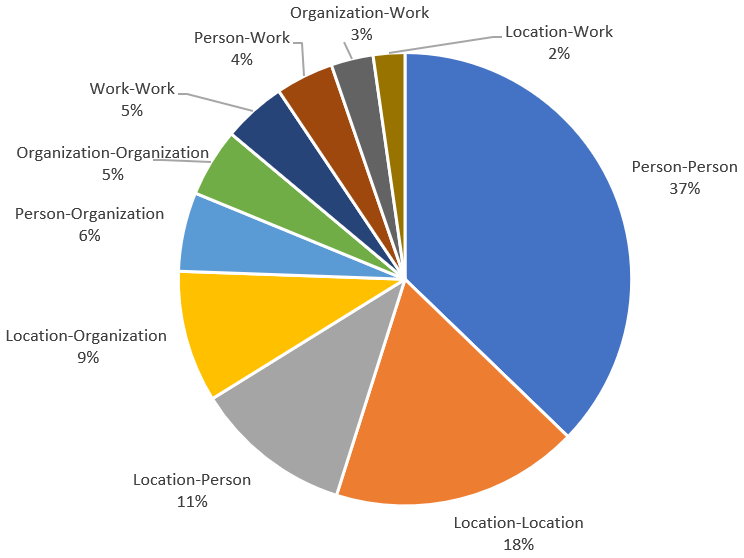}
    \caption{Distribution of the top ambiguity-pair types in PolysemyQA.}
    \label{fig:ambiguity-types}
\end{figure}

\begin{table}[t]
    \centering
    \newcommand{\appendixscoregain}[2]{#1~\textbf{(#2)}}
    \setlength{\tabcolsep}{8pt}
    {\small
    \begin{tabular}{@{}lcc@{}}
        \toprule
        Method & Same-type & Heterogeneous \\
        \midrule
        NaiveRAG & 47.38 & 62.16 \\
        BM25 & 50.67 & 59.21 \\
        \midrule
        GraphRAG & 38.27 & 44.47 \\
        HippoRAG & 43.65 & 70.03 \\
        RAPTOR & 30.20 & 51.35 \\
        Cog-RAG & 33.03 & 46.19 \\
        HyperRAG & 29.15 & 34.62 \\
        \midrule
        LightRAG & 40.80 & 61.18 \\
        DeNoM-LightRAG & \appendixscoregain{50.08}{+9.28} & \appendixscoregain{64.62}{+3.44} \\
        KG2RAG & 42.45 & 64.37 \\
        DeNoM-KG2RAG & \appendixscoregain{47.98}{+5.53} & \appendixscoregain{68.55}{+4.18} \\
        LinearRAG & 49.32 & 77.15 \\
        DeNoM-LinearRAG & \appendixscoregain{56.50}{+7.18} & \appendixscoregain{76.17}{-0.98} \\
        \bottomrule
    \end{tabular}
    }
    \caption{Performance on same-type and heterogeneous questions
    in accuracy (\%). Numbers in parentheses for DeNoM-enhanced methods denote
    the change relative to the corresponding base method.}
    \label{tab:ambiguity-type-performance}
\end{table}

We further analyze the type distribution of randomly sampled ambiguous pairs in
PolysemyQA.
The results are shown in Figure~\ref{fig:ambiguity-types}.
The five most frequent categories are person-person, location-location,
location-person, location-organization, and person-organization.
Among them, person name ambiguity and location name ambiguity account for large
proportions, which is consistent with real-world naming rules.

From the perspective of type relations, there are 178 ambiguous pairs where the
two entities belong to the same high-level category, accounting for 53.9\%;
there are 152 cross-category heterogeneous ambiguous pairs, accounting for
46.1\%.
This result shows that PolysemyQA contains both same-type and cross-type entity
ambiguity, while same-type ambiguity still accounts for a larger proportion.

When constructing reasoning and comparison questions, we typically require
the two same-name entities to be comparable with respect to the queried
attribute. Entities of the same type are more likely to meet this requirement.
For example, two locations or two people often have similar sets of
attributes but different attribute values. We therefore constructed all reasoning and
comparison questions in the PolysemyQA test set from randomly sampled
pairs of same-name entities of the same type.

For heterogeneous pairs, the queried attribute itself can help distinguish
relevant evidence from same-name noise. For example, when a person and a
location share a name, a question about a date of birth points to the person,
whereas a question about geographic coordinates points to the location.

To examine how differences in entity type affect GraphRAG performance,
we constructed a supplementary set of reasoning and comparison questions
from heterogeneous pairs of same-name entities.
Table~\ref{tab:ambiguity-type-performance} compares each method's accuracy
on this supplementary set with its accuracy on the reasoning and comparison
questions in the PolysemyQA test set.

All methods perform worse on same-type pairs. One possible explanation is that
when same-name entities share similar attributes and relations, evidence
about one entity can appear to support a claim about the other, making
such interference harder to filter out.
DeNoM yields larger gains on same-type pairs across all three base methods.
On LinearRAG, which does not explicitly model entity relations, DeNoM
improves accuracy by 7.18 percentage points on same-type pairs but reduces
it by 0.98 points on heterogeneous pairs. For heterogeneous pairs, type
differences may already guide retrieval toward relevant evidence.
Further filtering may then remove useful information.
In contrast, same-type entities lack these distinguishing type cues.
By making the evidence associated with each entity independently selectable,
DeNoM can use other constraints in the question to retain relevant evidence
and exclude conflicting information about a same-name entity.
Requiring comparable attributes thus helps PolysemyQA assess whether
systems can filter same-name entity noise when entity types alone offer
little guidance.

LightRAG, KG2RAG, and LinearRAG all outperform BM25 on heterogeneous
pairs. On same-type pairs, however, all eight original GraphRAG methods
score below BM25. This pattern is consistent with our hypothesis that
incorrect associations can weaken the benefits of graph structure when
same-name entities share similar attributes and relations. BM25 may also
benefit from rare, distinctive terms in the descriptions used to uniquely
identify each target in PolysemyQA.

Our objective is to investigate and mitigate the impact of same-name
entity noise on existing GraphRAG methods. We use text-based retrieval
as a reference for assessing the relative benefits of graph structure.
To evaluate DeNoM as a plug-in, we compare each GraphRAG method with and
without DeNoM while preserving its retrieval mechanism. Establishing the
general superiority of GraphRAG over text-based retrieval under polysemy
is beyond the scope of this study.

On same-type pairs, DeNoM narrows the gap to BM25 for LightRAG and
KG2RAG and enables LinearRAG to surpass BM25. These gains suggest that
DeNoM can help GraphRAG recover some of the performance lost to
same-name entity noise.

\subsection{Trap Questions and Evidence Attribution}

To assess how well systems retrieve and use evidence from a given corpus,
PolysemyQA defines answerability with respect to that corpus. A question
may have a known answer in the real world even when the corpus provides
no evidence for it. In such cases, systems should refrain from answering
on the basis of prior knowledge or unsupported inferences.

Same-name entities pose a particular challenge under this criterion.
The corpus may lack the requested information for the target entity
yet provide a plausible answer for another entity with the same name.
Evidence about the latter matches both the name and the queried attribute,
so a system may retrieve it and mistakenly attribute the answer to the
target.

We construct trap questions by pairing a constraint that uniquely
identifies the target with an attribute documented only for another
same-name entity. We use \emph{entity attribution conflict} to describe
the mismatch between the entity specified by the question and the one
to which the available evidence applies. The task is to recognize this
mismatch and distinguish the evidence belonging to the two entities.

For example, the trap question in Figure~\ref{fig:homogeneous-question-case}
asks for the seat of the county in which Bucyrus Township, Ohio, is located.
The passages place this township in Crawford County but do not identify
the county seat. They place another Bucyrus Township in Adams County,
North Dakota, and identify Hettinger as its county seat. The evidence
therefore supports \emph{Hettinger} as the seat of Adams County alone.
Using it as the answer would conflate the two townships.

PolysemyQA evaluates systems end to end, so retrieving sufficient evidence
to make the required judgment is part of the task. For reasoning and
comparison questions, systems must retrieve the facts needed to draw a
conclusion or compare entities. For trap questions, they must retrieve
enough information to determine whether the evidence for a candidate
answer applies to the entity specified in the question. Retrieving
sufficient evidence to establish the correct attribution is therefore
an integral part of the task, just as retrieving supporting facts is
essential for reasoning and comparison questions.

We instruct models to give a direct answer only when the retrieved
evidence supports that answer for the target entity. Under this protocol,
a direct answer represents the system's judgment that the evidence applies
to the target entity and that no attribution conflict exists. Accordingly,
we evaluate whether the model's response reflects a correct understanding
of the attribution conflict.

Trap questions thus test whether GraphRAG systems can distinguish evidence
about same-name entities and avoid hallucinations induced by attributing
that evidence to the wrong entity.

\section{Analysis of Entity Linking in Polysemous GraphRAG}
\label{app:entity-linking}

Entity disambiguation and linking identify which entity a mention denotes,
while node splitting separates entities conflated in a graph. Distinguishing
entities alone does not determine which evidence a question requires.
Context-aware reranking can improve relevance judgments, but it cannot
separate facts that always occur together in the same candidates.
However, jointly addressing knowledge granularity and question-aware
evidence selection in GraphRAG remains underexplored. DeNoM organizes
previously mixed knowledge into independently selectable nodes. It uses
the question context to select nodes and retains only the retrieved
attributes, relations, and textual evidence associated with them.

Entity linking typically assumes that each candidate in the target knowledge
base represents a single real-world entity. In graphs constructed automatically
from text, however, a single node may contain knowledge about several entities
with the same name. Even when a mention is linked to a node that contains
the intended entity, the associated evidence may include facts about other
entities. Mixed descriptions can also mislead the linker into selecting a
different node, leaving relevant evidence out of the answer context.
These two sources of error may help explain why applying LELA and RAISED
directly to the original graphs sometimes reduces QA accuracy
(Table~\ref{tab:filtering-methods}).

To examine the role of knowledge organization, we adapt LELA and RAISED
by restructuring the candidate nodes they use. We group entity descriptions
within each mixed node and reassign attributes and relations to the resulting
nodes according to the source texts. We then build candidate sets from these
nodes so that each mention can be linked to a node representing a single
concept. As shown in Table~\ref{tab:linking-with-decoupling}, restructuring
improves overall QA accuracy for both methods on all three GraphRAG systems.
The gains range from 1.58 to 5.42 percentage points for LELA and from
1.73 to 4.14 points for RAISED. These results suggest that separating
knowledge about same-name entities can also benefit existing linkers
in downstream QA.

\begin{table}[ht]
    \centering
    \setlength{\tabcolsep}{2pt}
    {\small
    \resizebox{\columnwidth}{!}{%
    \begin{tabular}{@{}llcccc@{}}
        \toprule
        \begin{tabular}[c]{@{}l@{}}Base\\method\end{tabular} &
        Method & Reason. & Comp. & Trap & Overall \\
        \midrule
        LightRAG & LELA & 42.24 & 36.61 & 11.52 & 25.43 \\
        & LELA (Restructured) & 49.50 & 42.08 & 16.06 & 30.85 \\
        \cmidrule(lr){2-6}
        & RAISED & 46.20 & 35.25 & 16.21 & 28.29 \\
        & RAISED (Restructured) & 50.82 & 39.07 & 20.30 & 32.43 \\
        \cmidrule(lr){2-6}
        & \textbf{DeNoM} & \textbf{55.12} & \textbf{45.90} & \textbf{23.18} & \textbf{36.72} \\
        \midrule
        KG2RAG & LELA & 50.50 & 32.24 & 16.21 & 28.44 \\
        & LELA (Restructured) & 53.80 & 33.61 & 18.78 & 30.85 \\
        \cmidrule(lr){2-6}
        & RAISED & 46.86 & 37.16 & 22.12 & 31.90 \\
        & RAISED (Restructured) & 51.49 & \textbf{41.80} & 20.90 & 33.63 \\
        \cmidrule(lr){2-6}
        & \textbf{DeNoM} & \textbf{56.43} & 40.98 & \textbf{28.33} & \textbf{38.22} \\
        \midrule
        LinearRAG & LELA & 58.42 & 34.15 & 15.45 & 30.40 \\
        & LELA (Restructured) & 60.06 & 39.61 & 14.85 & 31.98 \\
        \cmidrule(lr){2-6}
        & RAISED & 50.82 & 43.44 & 12.88 & 29.94 \\
        & RAISED (Restructured) & 55.78 & 45.90 & 16.21 & 33.41 \\
        \cmidrule(lr){2-6}
        & \textbf{DeNoM} & \textbf{64.02} & \textbf{50.27} & \textbf{19.09} & \textbf{37.92} \\
        \bottomrule
    \end{tabular}%
    }
    }
    \caption{QA accuracy (\%) on PolysemyQA. Restructured denotes variants
    of LELA and RAISED whose candidate nodes have been reorganized through
    knowledge decoupling. Bold scores indicate the highest accuracy in each
    column for each GraphRAG base method.}
    \label{tab:linking-with-decoupling}
\end{table}

Even after restructuring, both methods achieve lower overall QA accuracy
than DeNoM on all three systems. One possible explanation concerns how
question context guides candidate selection. LELA~\cite{haffoudhi2026lela}
and RAISED~\cite{polat2026select} both use the surrounding context to
evaluate candidates for an individual mention. When a question involves
several entities with the same name, separate linking decisions may leave
some relationships among the entities and their attributes unresolved.

For example, consider a question asking which city has a larger population,
Manchester in England or Manchester in New Hampshire. Both cities are
relevant. Even after linking both mentions correctly, the system must retain
the population figure for each city and preserve its association with the
correct location. Identifying what a mention refers to and determining
which evidence is needed to answer a question are related but distinct goals.

DeNoM uses the relationships expressed in the question to decide which
retrieved evidence to retain. Graph-based filtering uses connections to a
high-confidence seed to guide selection for other key concepts.
Discriminative filtering jointly encodes the full question, a key concept,
and a candidate node to assess how well the candidate satisfies the question's
constraints. Generative filtering considers relationships among the key
concepts and their candidate nodes in the context of the full question.
In each case, the selected nodes determine which attributes, relations,
and source passages reach the answer generation model. This focus on the
evidence needed to answer the question may help explain the remaining gap
in QA accuracy.

\section{Impact of Same-Name Entity Noise on GraphRAG}
\label{app:distractor-impact}

As shown in Table~\ref{tab:main-results}, GraphRAG methods lose their
advantage over text-based retrieval on PolysemyQA. Differences in question
types, task difficulty, and corpus composition across datasets make it
difficult to assess how much same-name entity noise contributes to this
pattern. We therefore compare two versions of the PolysemyQA corpus.
From the full corpus, we remove passages about same-name entities that
were not used to construct any questions. We refer to these passages as
same-name distractors. To control for corpus size, we replace the removed
passages with documents randomly sampled from 2WikiMultiHopQA alone
so that the two corpus versions contain approximately the same number
of tokens. For each corpus version, we build the graph for
each base method and evaluate it on the same test questions with the same
reference answers.

\begin{table}[ht]
    \centering
    \setlength{\tabcolsep}{2pt}
    {\small
    \resizebox{\columnwidth}{!}{%
    \begin{tabular}{@{}lccccc@{}}
        \toprule
        Method & \begin{tabular}[c]{@{}c@{}}Same-name\\distractors\end{tabular} &
        Reason. & Comp. & Trap & Overall \\
        \midrule
        LightRAG & $\times$ & 58.42 & 48.09 & 22.12 & 37.55 \\
        & $\surd$ & 41.58 & 40.15 & 13.03 & 27.01 \\
        \cmidrule{2-6}
        DeNoM-LightRAG & $\surd$ & 55.12 & 45.90 & 23.18 & 36.72 \\
        \midrule
        KG2RAG & $\times$ & 58.42 & 44.26 & 32.27 & 41.53 \\
        & $\surd$ & 49.83 & 36.34 & 23.48 & 33.03 \\
        \cmidrule{2-6}
        DeNoM-KG2RAG & $\surd$ & 56.43 & 40.98 & 28.33 & 38.22 \\
        \midrule
        LinearRAG & $\times$ & 69.31 & 56.01 & 24.09 & 43.19 \\
        & $\surd$ & 57.42 & 42.62 & 17.72 & 33.63 \\
        \cmidrule{2-6}
        DeNoM-LinearRAG & $\surd$ & 64.02 & 50.27 & 19.09 & 37.92 \\
        \bottomrule
    \end{tabular}%
    }
    }
    \caption{QA accuracy (\%) on the same PolysemyQA test questions with
    ($\surd$) and without ($\times$) same-name distractors in the corpus.
    We evaluate DeNoM on the full corpus.}
    \label{tab:ambiguous-corpus-impact}
\end{table}

Table~\ref{tab:ambiguous-corpus-impact} shows that the presence of same-name
distractors reduces accuracy across all three question types for each
base method. Overall accuracy drops by 10.54, 8.50, and 9.56 percentage
points for LightRAG, KG2RAG, and LinearRAG, respectively. Even when the
question clearly identifies the intended entity, merging its node with
those of other entities that share its name can introduce conflicting
evidence during retrieval. Using identical questions controls for question
type and intrinsic difficulty, while keeping the total token counts
approximately equal limits the effect of corpus size.

Among the LightRAG graphs in Figure~\ref{fig:graph-quality-rates},
PolysemyQA has the highest incorrect merge rate. On this dataset,
decoupling reduces that rate by about 75\% and, even without filtering,
improves LightRAG's overall accuracy by 5.35 percentage points in
Table~\ref{tab:ablation-large}. Together with the accuracy drop in
Table~\ref{tab:ambiguous-corpus-impact}, these findings support our
hypothesis that same-name entity ambiguity can impair GraphRAG performance
in part through incorrect node merging.

On the full corpus, DeNoM improves overall accuracy by 9.71 percentage
points for LightRAG, 5.19 for KG2RAG, and 4.29 for LinearRAG.
For all three systems, these gains bring QA performance closer to the
levels achieved without same-name distractors. This pattern holds across
all three question types, suggesting that the finer-grained filtering
enabled by knowledge decoupling can mitigate interference from same-name
entities while retaining the full corpus.

Table~\ref{tab:ablation-large} shows that filtering and decoupling alone
improve LightRAG's overall accuracy by 8.05 and 5.35 percentage points,
respectively. Even on the original graph, filtering can remove irrelevant
knowledge stored in separate nodes. However, node selection cannot separate
relevant and irrelevant facts merged into one node. With filtering held
fixed, decoupling further improves accuracy across all three question types,
with the largest gain of 3.00 percentage points on comparison questions.

The gains from decoupling and filtering may partly overlap. On the original
graph, retrieving a relevant node can
also bring in facts about an unrelated same-name entity. After decoupling,
LightRAG can rank the two nodes separately. The unrelated node may match
the question poorly and fall outside LightRAG's initial top-$k$ results.
Decoupling can thus prevent some noise from entering the retrieved context
before filtering begins. On some questions, either mechanism alone may
suffice to avoid an incorrect answer. When both nodes are retrieved,
decoupling still allows the filter to retain their evidence independently.

To put the additional gain from decoupling in context, we use LightRAG's
overall accuracy of 37.55\% without same-name distractors in
Table~\ref{tab:ambiguous-corpus-impact} as a reference. On the full corpus,
filtering alone reaches 35.06\%, leaving a gap of 2.49 percentage points.
Adding decoupling raises accuracy to 36.72\% and narrows the gap to
0.83 points. The 1.66-point gain thus closes about two-thirds of the gap
remaining after filtering alone.

\section{Reliability of Large Language Model Evaluation}

\begin{table}[t]
    \centering
    \begin{tabular}{lc}
        \toprule
        Question type & Accuracy (\%) \\
        \midrule
        Reasoning & 98 \\
        Comparison & 92 \\
        Trap & 98 \\
        \bottomrule
    \end{tabular}
    \caption{Manual verification accuracy of large language model evaluation.}
    \label{tab:llm-eval-reliability}
\end{table}

\begin{figure*}[t]
    \centering
    \includegraphics[width=\textwidth]{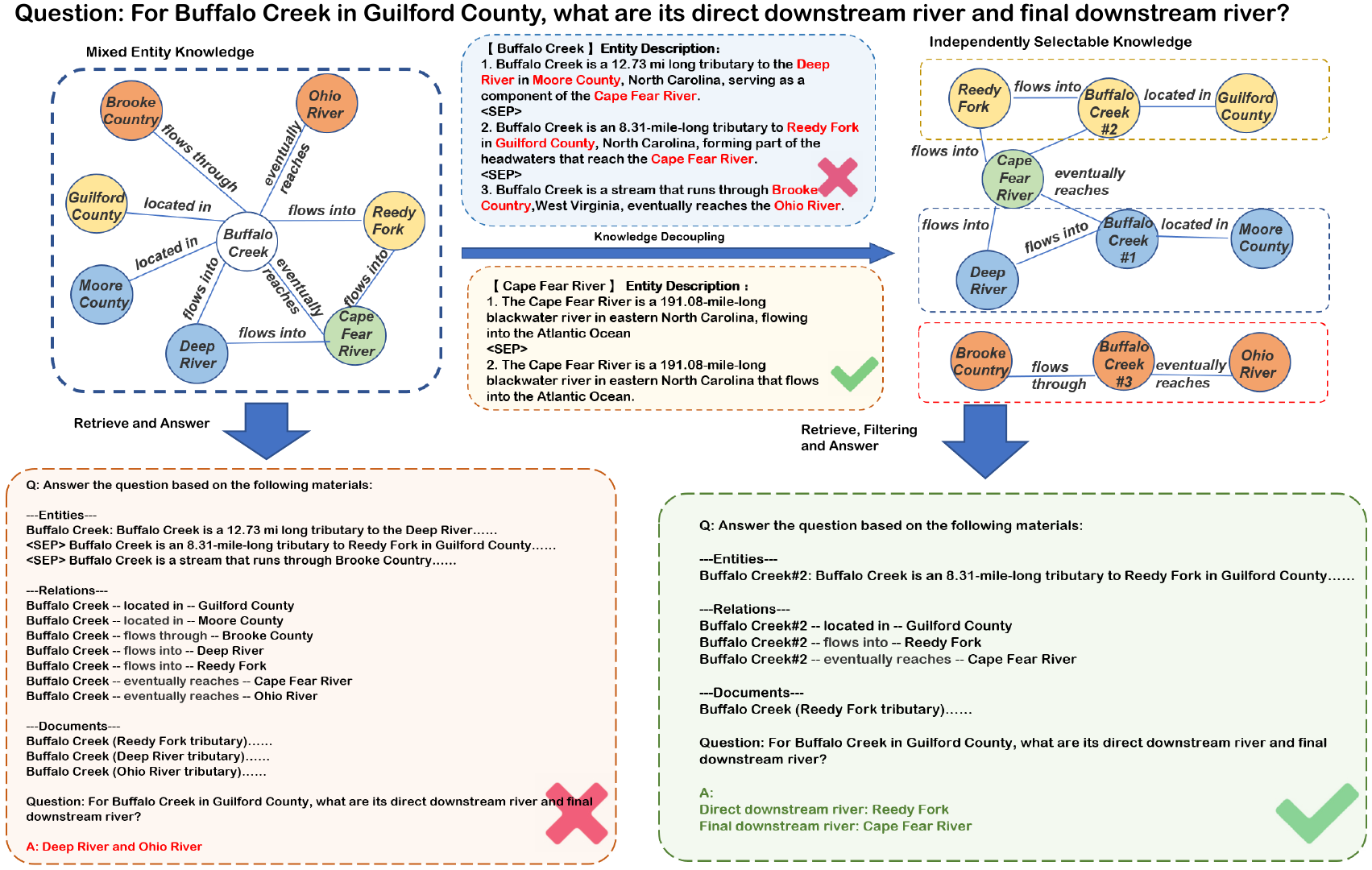}
    \caption{Case study of GraphRAG under polysemous scenarios before and after DeNoM-enhancement.}
    \label{fig:casestudy}
\end{figure*}

To verify the reliability of using a large language model to evaluate answer
accuracy on PolysemyQA, we manually review the evaluation results.
Specifically, we sample 50 instances from the original answers of the
three question types: reasoning, comparison, and trap questions.
For each question type, half of the samples are judged as correct by the large
language model, and the other half are judged as incorrect.

For reasoning and comparison questions, we mainly judge whether the model answer
is semantically consistent with the reference answer, without requiring exact matching.
If the model answer clearly points to the correct entity,
value, or comparison result, it is considered correct even if it differs from the reference answer in words.
For trap questions, we check whether the restricting attribute and the queried
attribute in the question indeed come from two same-name but different entities,
and confirm that the question subject does not have the queried attribute in the
given corpus.

The manual review results are shown in
Table~\ref{tab:llm-eval-reliability}.
Large language model judgments are highly consistent with human judgments across
all three question types.
Among them, comparison questions have a relatively lower consistency rate,
mainly because some answers differ in expression form.
For example, for the question ``Which Michael Jordan is older: the basketball
player or the computer scientist?'', the reference answer is ``the computer
scientist'', while the model may answer ``Michael I. Jordan''.
Since this person corresponds to the computer scientist in the question, the
answer should be considered correct.
However, the large language model sometimes judges it as incorrect because it
does not directly follow the form of the reference answer.
Although providing the original corpus to the large language model during
evaluation can reduce such errors, a small number of misjudgments caused by
expression differences are still difficult to avoid.
These few misjudgments mainly reflect a conservative bias that imposes stricter
requirements on answer form.
Therefore, this evaluation method does not overestimate the performance of
GraphRAG methods on PolysemyQA, and is acceptable to some extent.

\section{Case Study}
\label{app:case-study}

Figure~\ref{fig:casestudy} illustrates a question from PolysemyQA:
``For Buffalo Creek in Guilford County, what are its direct downstream river
and final downstream river?'' The county uniquely identifies the intended
stream. Yet LightRAG merges three streams named Buffalo Creek into a single
node, mixing their locations, downstream relations, and supporting passages.
Retrieving this node brings in evidence about all three streams. The model
incorrectly answers ``Deep River and Ohio River,'' combining the immediate
downstream river of one stream with the river ultimately reached by another.
This error illustrates how merging same-name entities during graph construction
can introduce spurious associations that interfere with retrieval and question
answering even when the user's intent is clear.

The three descriptions of Buffalo Creek extracted during graph construction
refer to different locations and downstream rivers, indicating that they
describe distinct streams. The two descriptions of the Cape Fear River,
by comparison, convey nearly identical information about the same river.
DeNoM reorganizes the knowledge about Buffalo Creek into three independently
selectable nodes while keeping both descriptions of the Cape Fear River
together. This allows the system to select evidence about each stream
independently while preserving connections across documents about the same
river.

Using Guilford County as a geographic constraint, DeNoM retains evidence
about the intended stream and filters out information about the other two.
The resulting context shows that Buffalo Creek in Guilford County flows
directly into Reedy Fork and ultimately reaches the Cape Fear River, enabling
the model to answer both parts of the question correctly. This illustrates
the observation in Section~4.1 that the granularity of knowledge organization
limits the granularity of noise filtering. When a node mixes relevant and
irrelevant facts, even a correct link to that node leaves those facts bundled
together. As discussed in Appendix~\ref{app:entity-linking}, identifying what
a mention refers to and determining which evidence is needed to answer a
question are related but distinct goals. Knowledge decoupling gives DeNoM
the finer control needed to retain the relevant downstream relations while
excluding conflicting evidence about the other streams.

\section{Noise in Retrieved Text Chunks}
\label{app:retrieval-noise}

We compare the text chunks retrieved by LightRAG with and without DeNoM
on PolysemyQA. As described in Section~\ref{sec:question-design}, we
construct questions from articles sampled under the same seed term and
their linked articles. PolysemyQA records which documents supplied the
facts used to construct each question and its reference answer.

For each question, we trace every retrieved chunk to its source document.
We count a chunk as noise if its document was not used to construct that
question, even if it was used to construct another question. To compute
the \emph{source-based text-chunk noise rate} for each question, we divide
the number of chunks counted as noise by the total number retrieved for
that question.
We then average these rates within each question type, giving each question
equal weight regardless of how many chunks the system retrieves for it.

\begin{figure}[ht]
    \centering
    \includegraphics[width=\columnwidth]{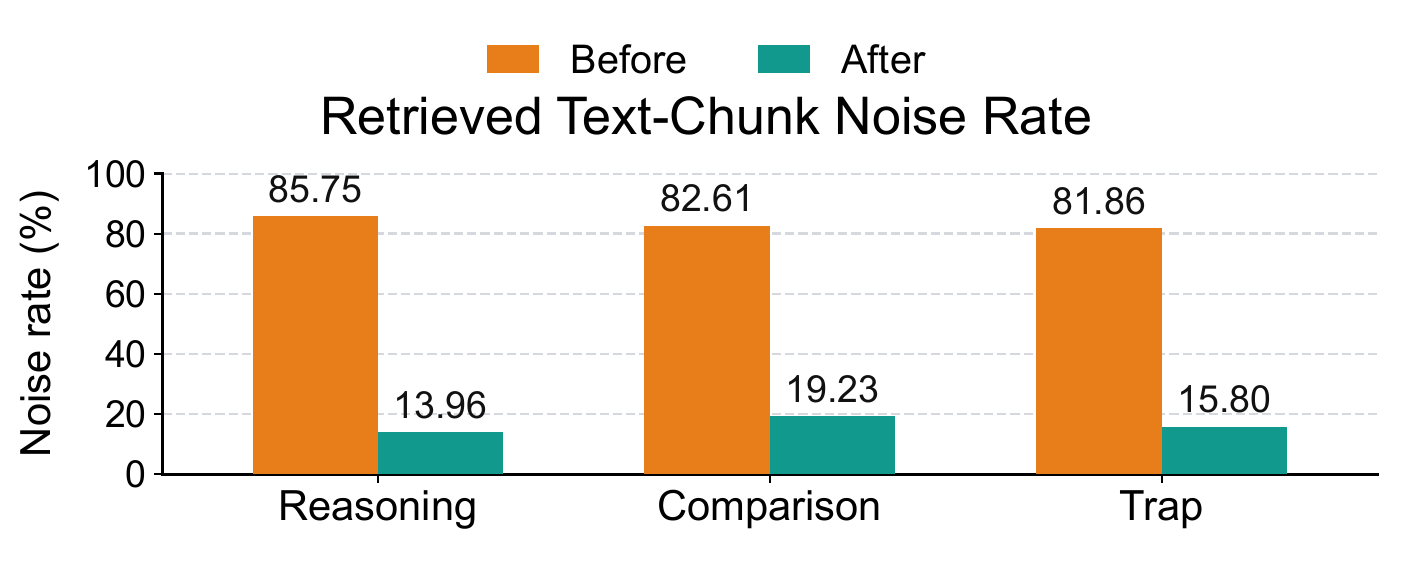}
    \caption{Average source-based text-chunk noise rates on PolysemyQA.
    Before and After denote LightRAG and DeNoM-LightRAG, respectively.}
    \label{fig:retrieval-noise}
\end{figure}

Figure~\ref{fig:retrieval-noise} shows that LightRAG's average noise rate
exceeds 80\% for each question type. With DeNoM, the average rate drops
from 85.75\% to 13.96\% for reasoning questions,
from 82.61\% to 19.23\% for comparison questions, and from 81.86\% to
15.80\% for trap questions. These results suggest that organizing mixed
knowledge into independently selectable nodes helps DeNoM reduce the
share of retrieved chunks from outside each question's source documents.
Across question types, the reductions in average noise rate follow the
same ordering as the gains in LightRAG's QA accuracy in Table~\ref{tab:main-results}.
Both are largest for reasoning questions, followed by trap questions and
then comparison questions. This pattern further supports the link between
same-name entity noise and QA performance.

\section{Additional Ablation Studies on KG2RAG and LinearRAG}
\label{app:additional-ablations}

Tables~\ref{tab:ablation-kg2rag} and~\ref{tab:ablation-linearrag} extend
the ablation study in Table~\ref{tab:ablation-large} to KG2RAG and LinearRAG.

\begin{table}[ht]
    \centering
    \setlength{\tabcolsep}{2pt}
    {\small
    \resizebox{\columnwidth}{!}{%
    \begin{tabular}{@{}cccccc@{}}
        \toprule
        \shortstack{Noise\\Filtering} & \shortstack{Knowledge\\Decoupling} &
        Reason. & Comp. & Trap & Overall \\
        \midrule
        $\times$ & $\times$ & 49.83 & 36.34 & 23.48 & 33.03 \\
        $\surd$ & $\times$ & 55.12 & 35.25 & 25.00 & 34.69 \\
        $\times$ & $\surd$ & 51.82 & 39.62 & 26.97 & 36.12 \\
        $\surd$ & $\surd$ & \textbf{56.43} & \textbf{40.98} & \textbf{28.33} & \textbf{38.22} \\
        \bottomrule
    \end{tabular}%
    }
    }
    \caption{DeNoM-KG2RAG ablation on PolysemyQA. Best accuracy (\%) per
    column in bold.}
    \label{tab:ablation-kg2rag}
\end{table}

\begin{table}[ht]
    \centering
    \setlength{\tabcolsep}{2pt}
    {\small
    \resizebox{\columnwidth}{!}{%
    \begin{tabular}{@{}cccccc@{}}
        \toprule
        \shortstack{Noise\\Filtering} & \shortstack{Knowledge\\Decoupling} &
        Reason. & Comp. & Trap & Overall \\
        \midrule
        $\times$ & $\times$ & 57.42 & 42.62 & 17.72 & 33.63 \\
        $\surd$ & $\times$ & 61.39 & 38.80 & 15.30 & 32.28 \\
        $\times$ & $\surd$ & 60.07 & 47.27 & \textbf{20.45} & 36.87 \\
        $\surd$ & $\surd$ & \textbf{64.02} & \textbf{50.27} & 19.09 & \textbf{37.92} \\
        \bottomrule
    \end{tabular}%
    }
    }
    \caption{DeNoM-LinearRAG ablation on PolysemyQA. Best accuracy (\%) per
    column in bold.}
    \label{tab:ablation-linearrag}
\end{table}

Filtering the original graph lowers LinearRAG's accuracy on comparison
and trap questions. LinearRAG connects entities to the sentences and
passages in which they appear. When a single node links texts about
different same-name entities, removing it may discard necessary evidence
along with irrelevant content. Filtering alone also lowers comparison
accuracy for KG2RAG, which explicitly models entity relations. Comparing
two same-name entities requires evidence about both, and filtering may
discard facts needed for one of them.

Decoupling makes evidence about different entities independently
selectable. On each question type where filtering alone hurts accuracy,
the full method outperforms the original baseline. Across all three
GraphRAG methods, adding decoupling to filtering improves accuracy on
every question type, with the largest gain in each case on comparison
questions. This pattern suggests that knowledge granularity matters
especially when an answer requires evidence about multiple entities
that share a name.

\section{Why Decouple Knowledge After Graph Construction?}
\label{app:decoupling-rationale}

We study how incorrectly merging same-name entities affects question
answering in existing GraphRAG systems. Many such systems merge nodes by
name to connect information across texts \cite{peng2025graph,guo2024lightrag}.
This simple rule effectively consolidates facts when the names refer to
the same entity. We therefore designed DeNoM to mitigate the effects of
incorrect merges while preserving the underlying graph construction
procedure. As a plug-in, DeNoM can also operate on previously constructed
graphs without repeating entity extraction, provided the graphs retain
individual descriptions and their associations with attributes, relations,
and source chunks.

Before merging two same-name nodes, a graph builder could compare their
descriptions to determine whether they refer to the same entity. Checking
every proposed merge requires repeated judgments even when a name refers
to only one entity in the corpus. For example, the two descriptions of the Cape Fear
River in Appendix~\ref{app:case-study} refer to the same river. Name matching
alone correctly groups them. More generally, suppose $n$ chunks each yield
one description of the same river. If the first description creates a node
and each subsequent description is checked against that node before merging,
the system makes $n-1$ semantic judgments. A separate LLM call for each
judgment can substantially increase construction costs for frequently
mentioned entities.

During incremental construction, the evidence available at each merge
depends on the order in which the system processes the corpus.
Early descriptions may omit distinguishing
details that later passages supply. For example, the locations and downstream
rivers in the Buffalo Creek descriptions in Appendix~\ref{app:case-study}
help distinguish three streams with the same name. DeNoM considers all
descriptions collected for a node together, so even details that appear
late in the corpus can inform how it groups earlier descriptions.

By default, DeNoM clusters the descriptions collected for each node after
graph construction. Clustering still incurs computational costs, but it
requires no separate LLM call for each merge.

When the graph construction procedure can be redesigned, a system could
use context to distinguish entities before merging nodes or cluster all
available descriptions before building the graph. Both approaches are
compatible in principle with the filtering mechanism in DeNoM. An incorrect
merge is not a prerequisite for filtering. What matters is that knowledge
about distinct concepts can be selected independently and that the question
guides which evidence to retain. Even when the graph represents same-name
entities separately, similarity in their names or descriptions may cause
the retriever to return evidence about several of them. Irrelevant facts
can then interfere with answer generation. Improving graph construction
and filtering retrieved evidence can therefore complement each other.

\section{Key Concept Extraction and Evidence Preservation}
\label{app:same-name-comparisons}

Consider the question ``Which Manchester has the larger population, the one
in New Hampshire or the one in England?'' Although the name ``Manchester''
appears only once, answering the question requires evidence about both cities.
Using the full question, the LLM can combine the shared name with each
geographic constraint to extract two distinct key concepts, ``Manchester
in New Hampshire'' and ``Manchester in England.'' DeNoM retrieves a separate
candidate set for each concept and uses the question context to select a
relevant node from each set. It can thus retain both population figures
and their associations with the respective cities while filtering out
evidence about other places named Manchester.

The quality of key concept extraction depends in part on how well the
underlying LLM interprets the question. If the model fails to associate
each geographic constraint with the shared name, it may extract only
``Manchester.'' Both cities may then appear in a single candidate set.
Since DeNoM selects one node per set, filtering may discard evidence
needed for one of the cities, even if the initial retrieval covered both.
This may help explain the slight drop in comparison accuracy in
Table~\ref{tab:ablation-large} when filtering is added to knowledge decoupling.

DeNoM imposes no fixed limit on the number of entities it can retain
under a single name. As Equation~\ref{eq:denom-selection} shows, each
extracted concept has its own candidate set. In the example above, the
risk of losing evidence arises when the LLM collapses two distinct concepts
into one during extraction. Improving the model's ability to interpret
how different constraints apply to a shared name could help preserve
evidence for all entities involved in a comparison.

Multi-hop questions often describe an intermediate entity without naming
it. Consider the question ``In what year was Alice's advisor born?'' To
answer it, a system must identify Alice's advisor and then determine that
person's birth year. The LLM can use the relationship expressed in the
question to extract two key concepts, ``Alice'' and ``Alice's advisor.''
DeNoM retrieves a separate candidate set for each concept. Selecting the
corresponding nodes can preserve evidence for both steps when the initial
context contains the advising relationship and the advisor's birth year.

As Equation~\ref{eq:denom-context-filtering} shows, DeNoM retains retrieved
attributes, relations, and textual evidence associated with any selected
node. Even if the advisor's node is not selected, selecting Alice's node
can preserve a retrieved passage identifying her advisor.

Together, these examples illustrate how key concepts can refer to entities
named in the question or identified through attributes and relations.
Preserving evidence across reasoning steps in this way may help explain
DeNoM's gains on the general multi-hop QA datasets in
Table~\ref{tab:main-results}.

In trap questions, different key concepts can lead to evidence about
distinct entities that share a name. Consider the question in
Figure~\ref{fig:heterogeneous-question-case}, ``The geographic entity named
Budai is associated with which Buddhist dynasty?'' The LLM can extract
two key concepts, ``The geographic entity named Budai'' and ``Buddhist
dynasty.'' DeNoM retrieves a separate candidate set for each concept and
selects the most relevant node from each set.

When the initial context contains both pieces of evidence, the first
selection can preserve the geographic information identifying Budai
Township, while the second can preserve the fact that the monk Budai
lived during the Later Liang dynasty. Together, these facts reveal that
the evidence about the dynasty concerns the monk, not the township.
Thus, even when a question uniquely identifies its target, recognizing
an attribution conflict may require evidence about multiple same-name
entities. DeNoM's filtering strategy is therefore compatible with the
evaluation criterion for trap questions, as it can retain the evidence
needed to identify the conflict while removing irrelevant information.

\section{Hardware and Software Environment}

All experiments were conducted on a desktop running Windows 11 with an
AMD Ryzen 5 7500F CPU, 32 GB of system memory, and an NVIDIA GeForce RTX 4070
Ti SUPER GPU with 16 GB of VRAM. The software environment is Python 3.10.19, PyTorch 2.5.1 with CUDA 12.4,
Transformers 4.57.6, NumPy 2.2.6, and scikit-learn 1.7.2.

\section{Prompts for Question Construction}
\label{app:prompts}

\begin{figure*}
    \centering
    \includegraphics[width=\textwidth]{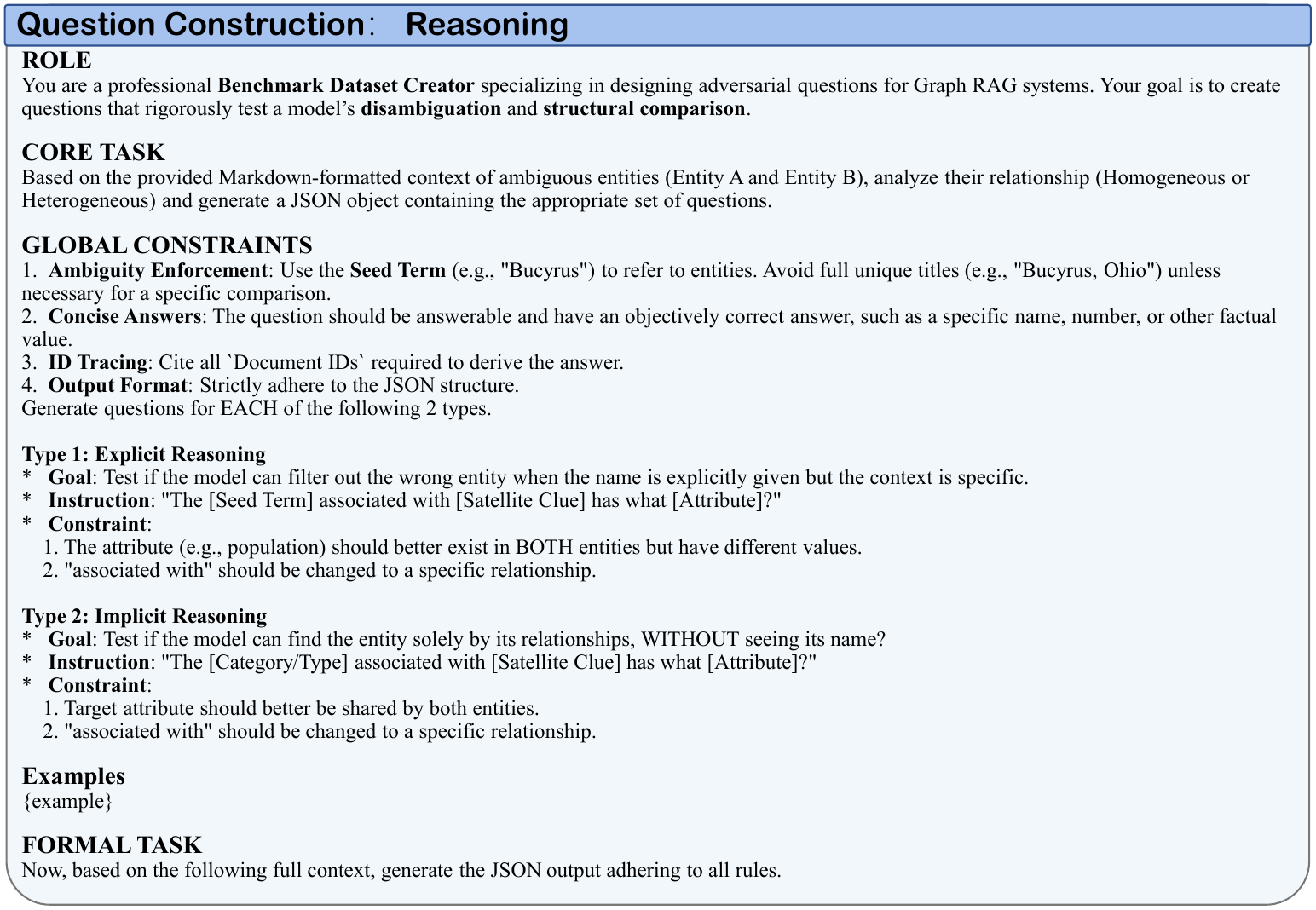}
    \caption{Prompt for reasoning-question construction.}
    \label{fig:reasoning-question-construction}
\end{figure*}

\begin{figure*}
    \centering
    \includegraphics[width=\textwidth]{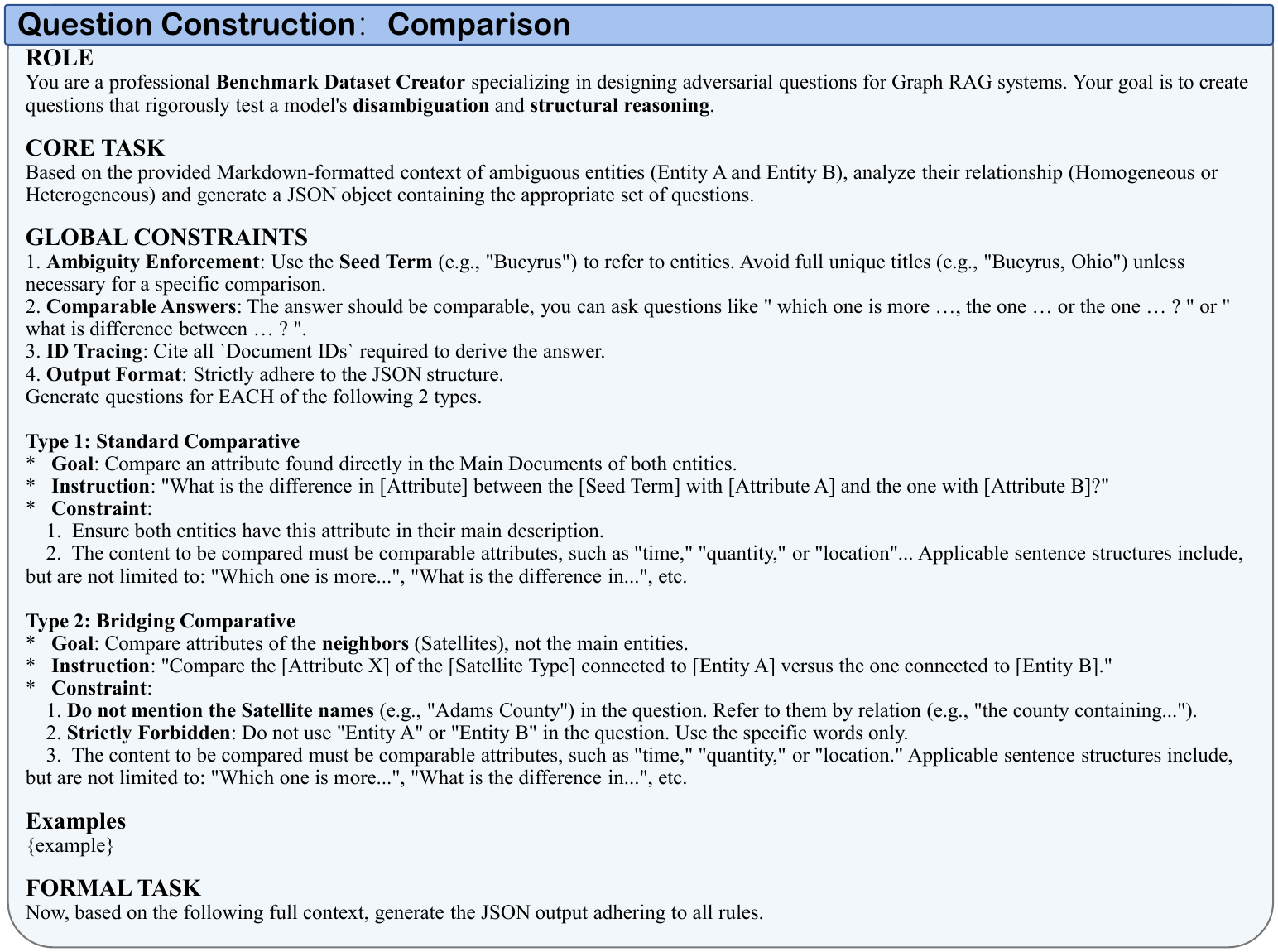}
    \caption{Prompt for comparison-question construction.}
    \label{fig:comparison-question-construction}
\end{figure*}

\begin{figure*}
    \centering
    \includegraphics[width=\textwidth]{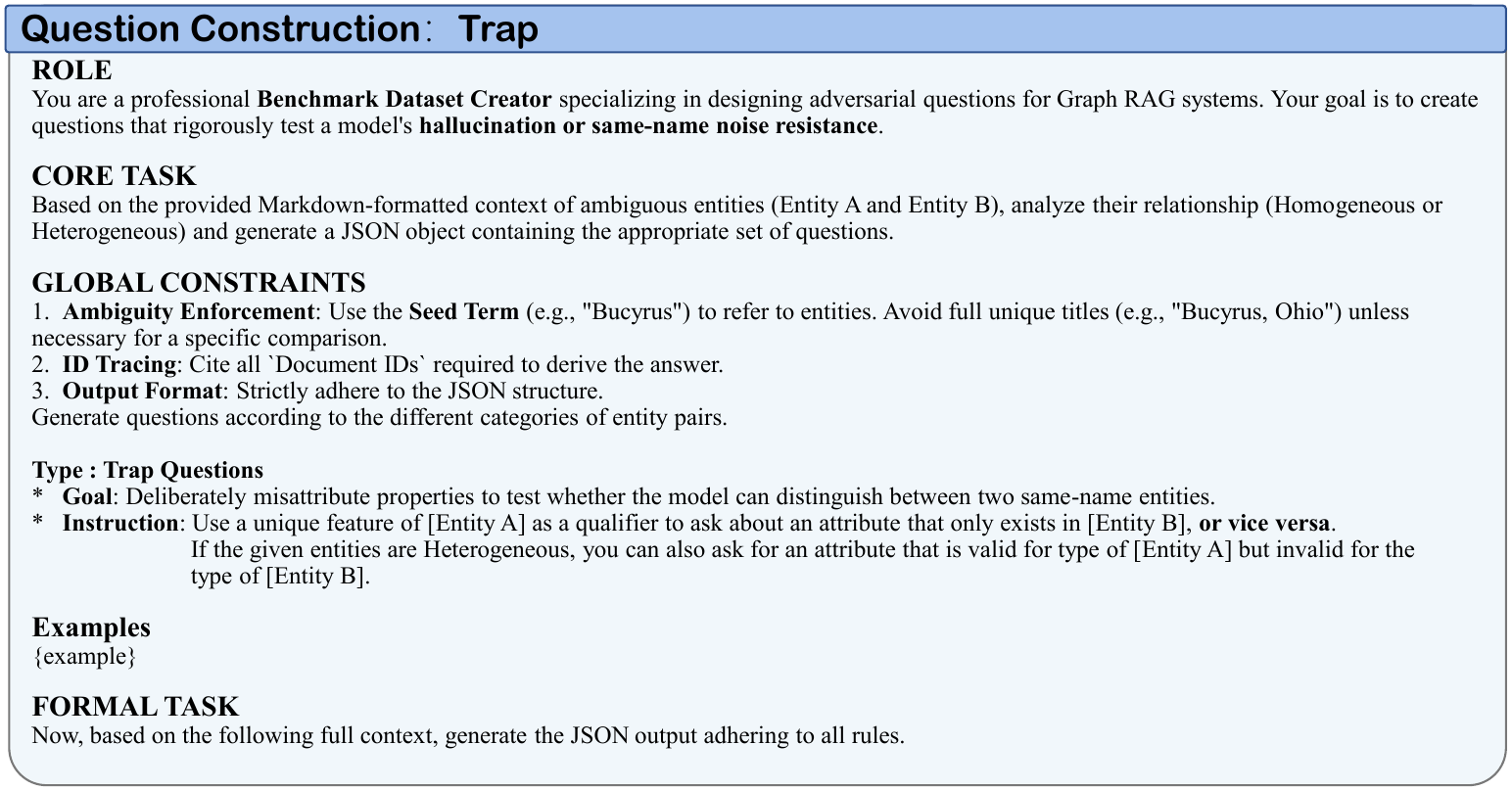}
    \caption{Prompt for trap-question construction.}
    \label{fig:trap-question-construction}
\end{figure*}

\begin{figure*}
    \centering
    \includegraphics[width=\textwidth]{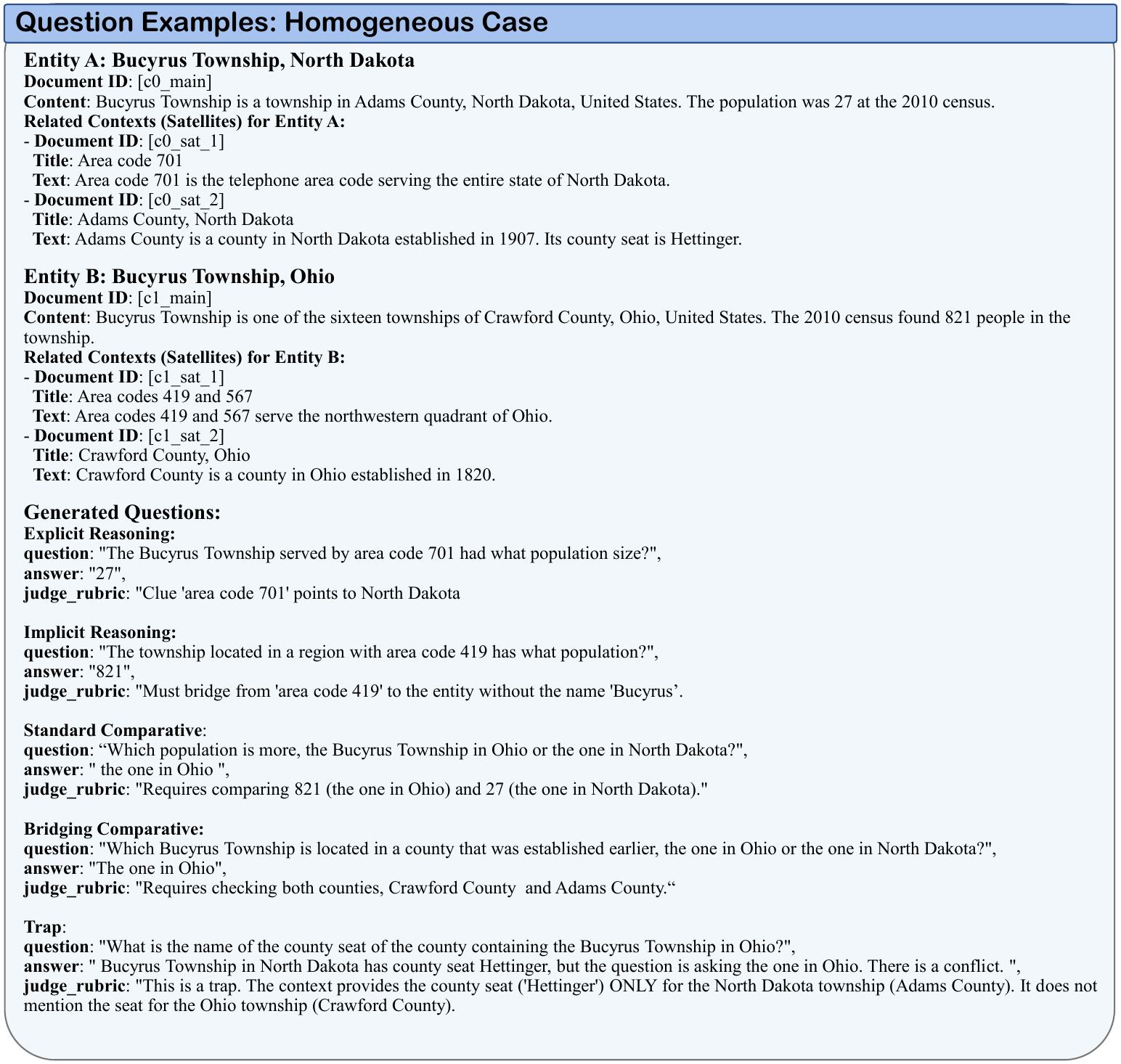}
    \caption{Example prompt for homogeneous ambiguity cases.}
    \label{fig:homogeneous-question-case}
\end{figure*}

\begin{figure*}
    \centering
    \includegraphics[width=\textwidth]{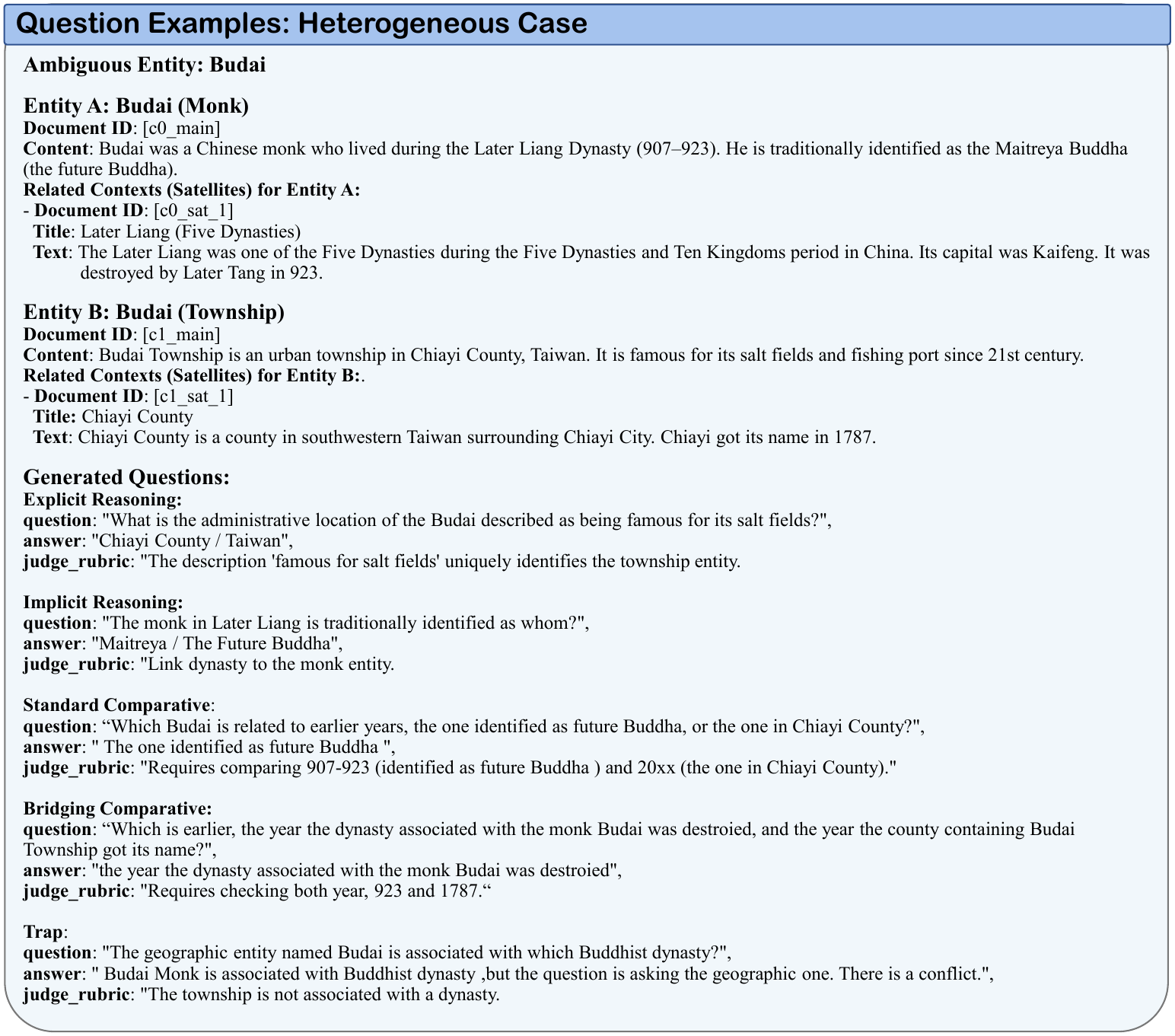}
    \caption{Example prompt for heterogeneous ambiguity cases.}
    \label{fig:heterogeneous-question-case}
\end{figure*}

\begin{figure*}
    \centering
    \includegraphics[width=\textwidth]{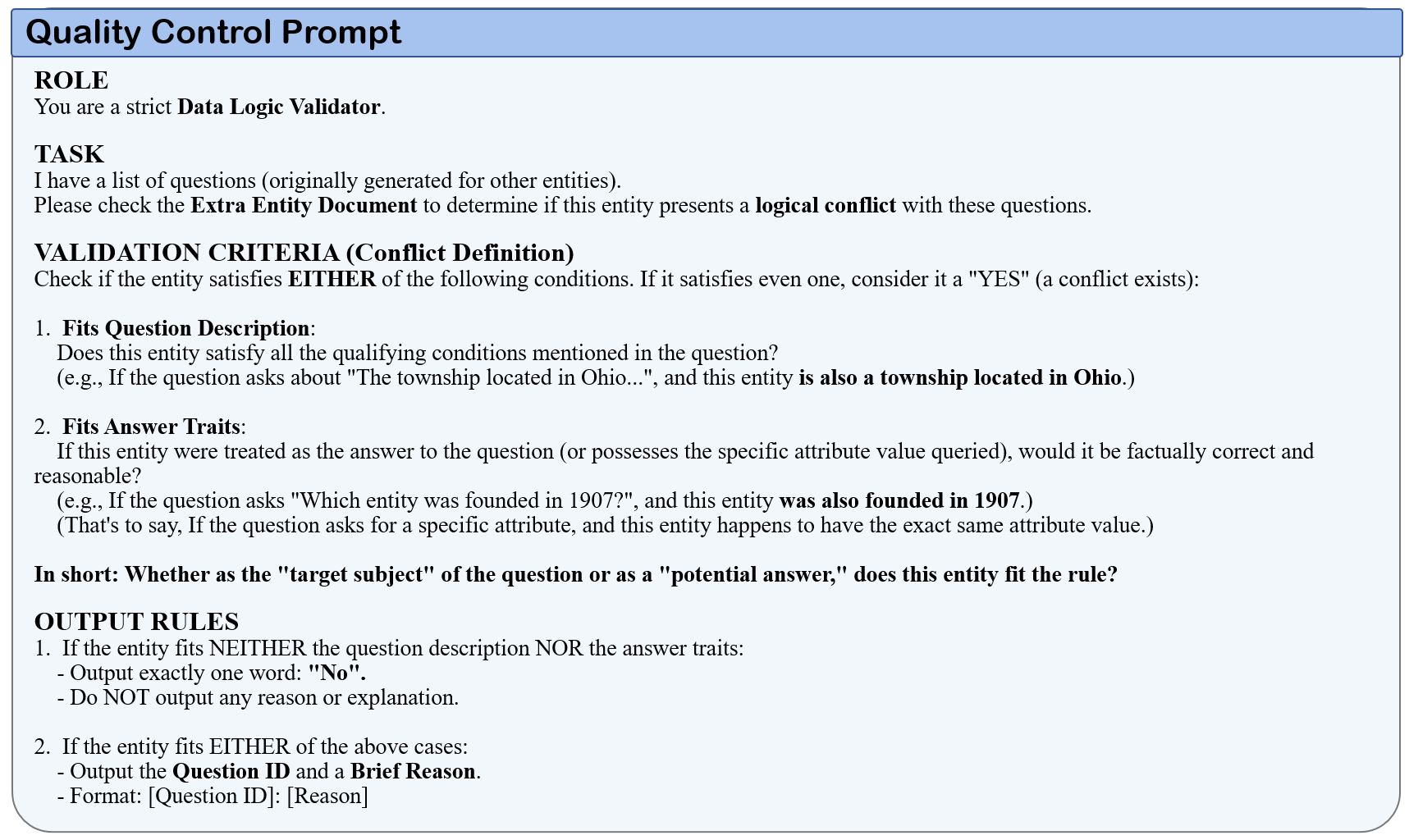}
    \caption{Prompt for quality control during question construction.}
    \label{fig:quality-control-prompt}
\end{figure*}

We provide representative prompts for constructing reasoning, comparison,
and trap questions, along with examples of homogeneous and heterogeneous
ambiguity and the prompt for quality control.
These prompts specify the input corpus, task constraints, expected output
format, and examples used to guide question construction.
They are shown in Figures~\ref{fig:reasoning-question-construction}
to~\ref{fig:quality-control-prompt}.

\end{document}